\documentclass{techreport}
\usepackage{textcomp,listings}
\let\reportMono\ttdefault
\usepackage[scale=0.95]{sourcecodepro}

\let\ttdefault\reportMono
\usepackage{algorithm,algpseudocode,placeins}
\definecolor{codebg}{HTML}{F6F8FA}
\definecolor{codestring}{HTML}{376D67}
\definecolor{codemuted}{HTML}{6D7884}
\algrenewcommand\algorithmicrequire{\textbf{Input:}}
\algrenewcommand\algorithmicensure{\textbf{Output:}}
\algrenewcommand\alglinenumber[1]{\scriptsize\color{gray}#1:}
\algrenewcommand\textproc[1]{\texttt{#1}}
\algrenewcommand\Call[2]{\textproc{#1}(#2)}
\algrenewcommand\algorithmiccomment[1]{\hfill{\footnotesize\color{codemuted}$\triangleright$~#1}}

\lstdefinestyle{reportcode}{
  language=Python,
  basicstyle=\ttfamily\fontsize{9.4}{11.8}\selectfont,
  keywordstyle=\bfseries\color{reportblue},
  stringstyle=\color{codestring},
  commentstyle=\itshape\color{codemuted},
  backgroundcolor=\color{codebg},
  frame=l,framerule=1.2pt,rulecolor=\color{reportblue},
  framesep=7pt,framexleftmargin=0pt,
  xleftmargin=8pt,xrightmargin=8pt,
  aboveskip=6pt,belowskip=6pt,
  numbers=none,showstringspaces=false,keepspaces=true,
  columns=fixed,basewidth=0.57em,upquote=true,
  breaklines=true,breakatwhitespace=false,tabsize=4,
  captionpos=t
}
\newcommand{\chip}{RUAcc-3D}
\newcommand{\mtag}[1]{\textsuperscript{\tiny\color{black!65}#1}}
\newcommand{\fitwidth}[1]{\sbox0{#1}\ifdim\wd0>\linewidth\resizebox{\linewidth}{!}{\usebox0}\else\usebox0\fi}

\title{\chip{}: Toward Practical Robot-Use Agents via Chip and Harness Co-Design}
\author{%
  \textbf{Dongzhan Zhou}$^{1}$, \textbf{Xinchi Zhou}$^{2}$, \textbf{Ming Yang}$^{2}$,
  \textbf{Gang Wu}$^{2}$, \textbf{Wanli Ouyang}$^{2,4}$, \textbf{Weinan Zhang}$^{1,3}$\\[5pt]
  $^{1}$Shanghai Artificial Intelligence Laboratory\quad
  $^{2}$LibSemi AI\quad
  $^{3}$Shanghai Jiao Tong University\quad
  $^{4}$The Chinese University of Hong Kong\\[5pt]
  {\footnotesize\color{reportblue}\texttt{\{zhoudongzhan, zhangweinan\}@pjlab.org.cn}\quad
    \texttt{\{xinchi.zhou, ming.yang, gang.wu, wanli.ouyang\}@libsemi.ai}\quad
    \texttt{wanli.ouyang@ie.cuhk.edu.hk}}
}
\date{}
\hypersetup{pdftitle={RUAcc-3D: Toward Practical Robot-Use Agents via Chip and Harness Co-Design},pdfauthor={Dongzhan Zhou, Xinchi Zhou, Ming Yang, Gang Wu, Wanli Ouyang, Weinan Zhang},pdfsubject={},pdfkeywords={}}

\begin{document}
\maketitle

\begin{abstract}
Robot-use agents (RUAs) built on large language models solve diverse manipulation tasks without task-specific training,
but remain too slow for practical deployment: a single episode often takes tens of minutes, with roughly 80\% of total
time spent in single-stream token decoding. Optimizing the agent harness alone cannot deliver deployable speed without
dedicated low-latency serving. We therefore co-design both the accelerator and the agent harness around this
memory-bandwidth bottleneck. On the chip side, we design \chip{}, a realizable 3D-stacked accelerator placing DRAM directly above 128
cores (64\,TB/s), paired with co-designed kernels that sustain over 96\% of 3D DRAM bandwidth in
decode and up to 67.8\% whole-chip Tensor MFU in prefill; in architectural simulation, it decodes one stream at about
3,300 tokens per second across contexts up to 640K tokens and retains 85\% of its decode speed at one third
of its compute-clock frequency. Because decode still dominates on \chip{}, we pair it with a general,
stateless tool layer that computes geometry from public observations, refuses unsafe or unreachable actions before
execution, and stabilizes low-level motion inside the executor. Evaluated on open-weight DeepSeek-V4.1-Flash, the tool
layer raises RoboDojo leaderboard success rate from 11.1\% to 29.4\% while
cutting decode tokens per success by 65\%. Combined with \chip{}, inference time per successful task
drops on RoboDojo from about 160 minutes on the official API to about 8 minutes on
\chip{} and under 3 minutes with the tool layer (56.4$\times$ total speedup), and on
LIBERO-Pro from about 11 minutes to under half a minute (22.2$\times$ total speedup).

\end{abstract}

\section{Introduction}\label{sec:intro}
End-to-end vision-language-action (VLA) models achieve fast reactive control~\cite{brohan2023rt2,kim2024openvla,black2024pi0},
but their accuracy degrades under layout shifts~\cite{liberopro} and long-horizon memory tasks~\cite{robodojo}.
Large language model (LLM) agents close this generalization gap through closed-loop perception, reasoning, and tool use
without task-specific training~\cite{ahn2022saycan,huang2022inner,liang2023cap,huang2023voxposer,huang2024rekep,shi2026maestro},
a paradigm we refer to as \emph{agentic embodiment} or \emph{robot-use agents} (RUAs). Recent progress in
harnesses~\cite{capx2026,harnessvla,uniroboagent,openrua2026,roboprobe2026,chen2026volo,ora2026code},
memory~\cite{zha2024droc,wang2025karma,lei2026robomemory,robotuse2026}, and
self-improvement~\cite{wang2023voyager,tziafas2024lrll,xie2026uniskill,aspire2026,liu2026roboevo} has steadily raised
task success. Latency, however, still blocks deployment~\cite{shi2026maestro,chen2026volo,lei2026robomemory,sridhar2026memer,galbot2026astra}:
a single episode can take tens of minutes~\cite{ora2026code}. While smaller models or leaner harnesses can trim
reasoning overhead, reaching practical speed with frontier-scale capability requires co-designing both dedicated
serving hardware and the agent harness.

Profiling over a thousand trajectories of an open-source RUA~\cite{ora2026code} across LIBERO-Pro and RoboDojo shows
that the robot spends over 90\% of each episode waiting for the model, with single-stream decode consuming
roughly 80\% of total time. Although multimodal history exceeds 100k tokens per call, the context grows by
appending: over 90\% of each request hits the prefix KV cache, keeping uncached input only about
5$\times$ larger than output. Because parallel prefill runs far faster than autoregressive decode, decode
dominates across every serving system we study. Unlike asynchronous software agents, a physical robot runs a strictly
sequential single-stream loop; request batching~\cite{kwon2023vllm,zheng2024sglang} raises aggregate server
throughput, but cannot shorten one robot's critical path. On open-weight DeepSeek-V4.1-Flash~\cite{deepseekv41}, each
decoded token streams roughly 13\,GB of active weights, capping the official API near 170
tokens per second and turning single-stream decode into a memory-bandwidth wall.

We address both factors of this bottleneck jointly. On the chip side, we design \chip{}, a realizable 3D-stacked
accelerator that places DRAM directly above 128 cores (64\,TB/s), coupled with
co-designed kernels that saturate over 96\% of sustained DRAM bandwidth in decode and up to 67.8\% whole-chip Tensor
MFU in prefill. In architectural
simulation, \chip{} decodes a single stream at about 3,300 tokens per second across contexts up to 640K
tokens, loses only 15\% of decode speed at one third of its compute-clock frequency, and cuts inference time per
success by roughly 20$\times$ over the official API with the agent unchanged. Because physical 3D-stacking
limits cap further memory-bandwidth scaling and decode still takes about 85\% of time on \chip{},
reducing the tokens the agent generates is a practical way to push speed further. We therefore pair \chip{} with a general, stateless tool
layer built solely on public observations and robot kinematics. It computes surface, grasp, and reachability geometry
directly, refuses invalid commands before execution with actionable fixes, and handles low-level motion stability
inside the executor at zero token cost. This layer cuts decode tokens per success by 13\% on LIBERO-Pro
and 65\% on RoboDojo, while raising RoboDojo leaderboard success rate from 11.1\% to
29.4\%.

Combining \chip{} with the tool layer yields multiplicative gains: the chip shortens each decode step while the harness
cuts avoidable steps and failed episodes. Measuring inference time per successful task (including failed episodes),
RoboDojo drops from about 160 minutes on the official API to about 8 minutes on
\chip{} and under 3 minutes with the tool layer (56.4$\times$ total speedup). On
LIBERO-Pro, inference time per success falls from about 11 minutes to under half a minute
(22.2$\times$ total speedup), establishing a full-stack path toward deployable robot-use agents.

In summary, this report makes three contributions:
\begin{enumerate}
  \item \textbf{Systematic workload profiling of robot-use agents} (Section~\ref{sec:workload}). Through a fine-grained
  runtime analysis of over a thousand single-arm and dual-arm RUA episodes, we show that roughly 80\% of episode time
  goes to single-stream decode and formalize this memory-bandwidth bottleneck via a workload-level roofline.
  \item \textbf{\chip{}: a 3D-stacked accelerator and kernel stack for single-stream decode} (Sections~\ref{sec:chip}
  and~\ref{sec:res-chip}). We co-design a realizable, memory-centric architecture and execution kernels sustaining over
  96\% DRAM bandwidth in decode, up to 67.8\% Tensor MFU in prefill, and 3,300\,tok/s per stream up to 640K
  context, delivering a 20$\times$ speedup over the official API.
  \item \textbf{Chip and harness co-design for deployable RUAs} (Sections~\ref{sec:tools}, \ref{sec:res-tools},
  and~\ref{sec:res-combined}). Combining \chip{} with a transferable, geometry-aware tool layer cuts decode tokens per
  success by 13\% on LIBERO-Pro and 65\% on RoboDojo (raising RoboDojo success rate from
  11.1\% to 29.4\%), achieving 22.2$\times$ and
  56.4$\times$ multiplicative speedups.
\end{enumerate}

\section{Profiling}\label{sec:workload}
Prior inference profiling in robotics has focused largely on end-to-end vision-language-action
policies~\cite{vishwanathan2026vla,zhou2026vlaxpu,jung2026beyondllm,xu2026vlahwbench}. Agentic
embodiment operates in a markedly different regime: a single robot executes a
long sequence of multimodal LLM calls interleaved with local perception, motion planning, and physical interaction.
Although existing agentic systems are known to be slow, it has remained unclear how episode time splits among
multimodal prefill, token decoding, local robotics tools, and execution. To answer this question and ground our
hardware design, we profile over a thousand trajectories of ORA~\cite{ora2026code} driving
DeepSeek-V4.1-Flash~\cite{deepseekv41} on the single-arm LIBERO-Pro~\cite{liberopro} and dual-arm
RoboDojo~\cite{robodojo} benchmarks.

Each episode consists of model time and local time. Model time includes fixed per-call overhead, prefill, and decode;
local time covers robotics tools, physical execution, and request assembly. To place all trajectories on a uniform
serving baseline, we time every model call using the measured speeds of the official DeepSeek API: 170
output tokens per second, 60k uncached input tokens per second, and 2.0\,s of fixed overhead
per call. Local phases use unit costs measured on an RTX~5090 workstation (Appendix~\ref{app:measurement}).

\subsection{Decode Dominates}\label{sec:workload-decode}

\begin{figure}[t]
\centering
\includegraphics[width=\linewidth]{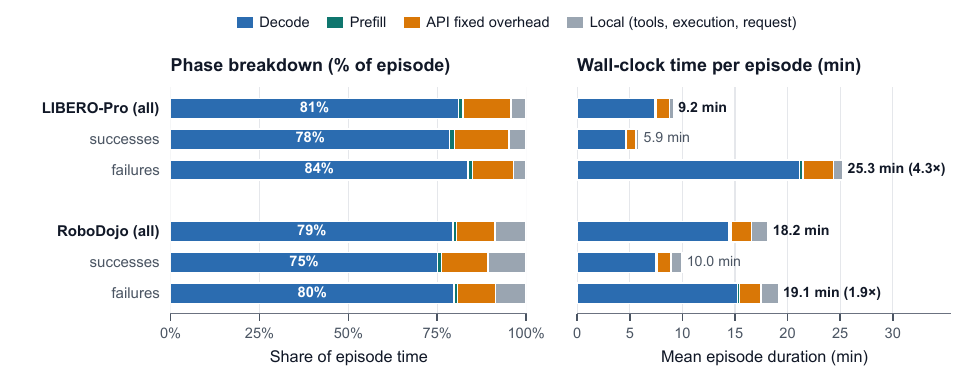}
\caption{Episode time breakdown for original ORA timed at official API speeds. Left: share of episode time by phase
across both benchmarks, split into successes and failures; decode takes 75\%--85\%
in every group. Right: absolute mean episode duration in minutes stacked by the same phases; failed episodes last
4.3$\times$ longer than successes on LIBERO-Pro and 1.9$\times$ longer on RoboDojo.}
\label{fig:profile}
\end{figure}

Across both benchmarks, the robot spends nearly the entire episode waiting for the model: 96\%
on LIBERO and 91\% on RoboDojo. Decode alone accounts for 81\% and
79\% of total episode time (Figure~\ref{fig:profile}). Per-call API overhead ranks second at
11\% to 14\%. Prefill takes only about 1\%, while
tools, physical execution, and request assembly together account for 4\% on LIBERO and
9\% on RoboDojo.

This phase split reflects the structure of agentic control rather than isolated tasks or timing assumptions. Decode
takes 75\% to 85\% of episode time across both successes and failures,
across all eight LIBERO-Pro suites, and on both single-arm and dual-arm robots. The conclusion also holds under conservative timing assumptions: even if local phases run 3$-$6$\times$
slower, decode still accounts for 72\% on LIBERO-Pro and 77\% on
RoboDojo; under a four-times slower prefill rate, it remains 78\% and
77\% (Appendix~\ref{app:measurement}).

\subsection{Why Decode Dominates, and When}\label{sec:workload-condition}

Decode dominance contradicts the common intuition that long-context workloads are prefill-bound. On average, each call
carries 158k input tokens on LIBERO and 194k on RoboDojo, compared to only
2,033 and 2,501 output tokens. However, an agent's context grows strictly by
appending: each request repeats the prior history and appends only the latest observation and tool output. As a result,
the prefix cache serves 92.4\% of input tokens on LIBERO and 94.1\% on RoboDojo. The uncached
input is therefore only 5.9 times the output on LIBERO and 4.6 times on RoboDojo. Moreover,
prefill processes all new tokens in parallel, whereas decode reads the model weights again for every generated token.

Let $U$ denote uncached input tokens, $O$ output tokens, $P$ prefill speed, and $D$ decode speed. Decode takes longer
than prefill if and only if
\begin{equation}\label{eq:condition}
  \frac{P}{D} \;>\; \frac{U}{O}.
\end{equation}
The right side is a workload property, roughly 5 here. The left side is a serving property, reaching
353 on the official DeepSeek API. Decode dominance thus holds by more than an order of magnitude.

\begin{figure}[t]
\centering
\includegraphics[width=\linewidth]{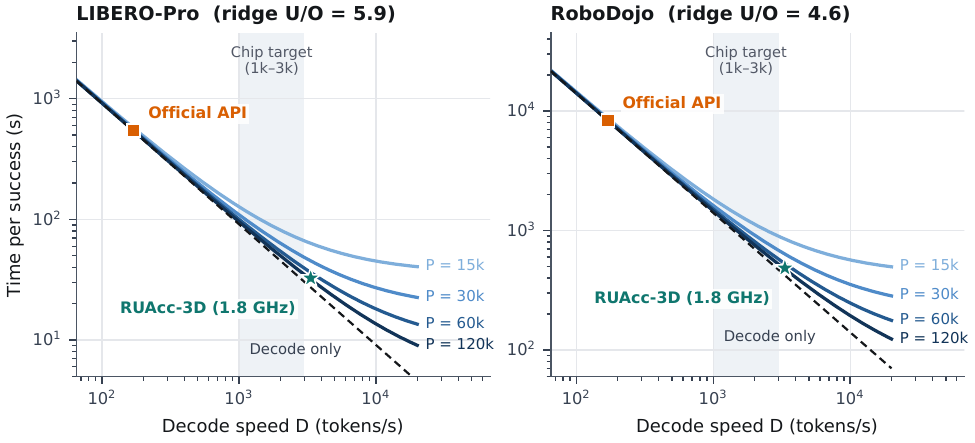}
\caption{Inference time per success of the original trajectories against decode speed, one line per prefill speed
(Equation~\ref{eq:roofline} with $c = 0$). On the slope of $-1$, only decode matters. Serving systems are marked;
the shaded band is the chip's decode target of 1k--3k\,tok/s.}
\label{fig:roofline-decode}
\end{figure}

\begin{figure}[t]
\centering
\includegraphics[width=\linewidth]{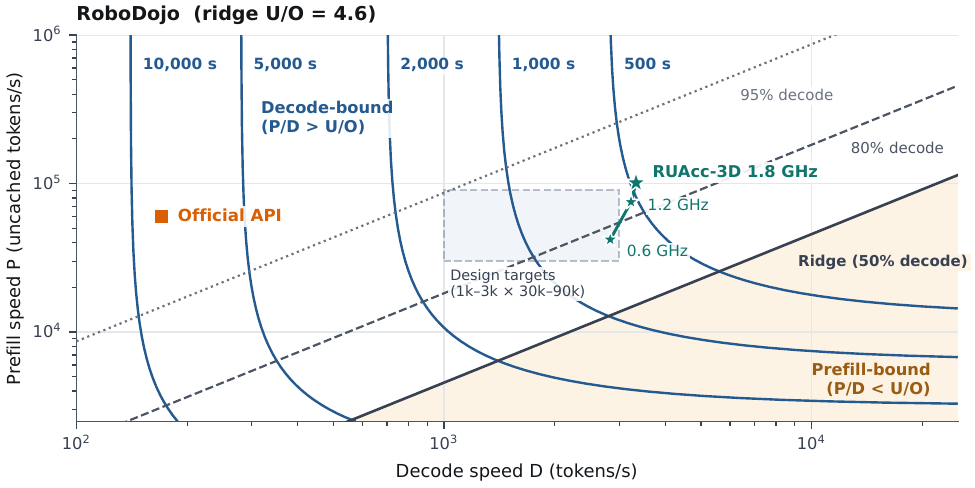}
\caption{Lines of equal inference time per success over decode and prefill speed (RoboDojo), with the lines where
decode takes 50\%, 80\% and 95\% of inference time. Above the ridge the lines are nearly vertical: the decode speed
alone sets the time.}
\label{fig:roofline-map}
\end{figure}

\paragraph{A roofline view.}
Condition~\eqref{eq:condition} defines the ridge point of a workload-level roofline model~\cite{williams2009roofline}.
For a batch with $U$ uncached input tokens, $O$ output tokens, $N$ calls, and $S$ successes served at prefill speed
$P$, decode speed $D$, and fixed overhead $c$ per call, the inference time per success is
\begin{equation}\label{eq:roofline}
  T(P, D, c) \;=\; \frac{U/P + O/D + c\,N}{S}.
\end{equation}
At the official API speeds, Equation~\eqref{eq:roofline} yields 9,476.6\,s per RoboDojo success, matching
Table~\ref{tab:main}. The line $P/D = U/O$ separates two regimes (Figures~\ref{fig:roofline-decode}
and~\ref{fig:roofline-map}). Above this ridge, inference time scales inversely with decode speed and is nearly
insensitive to prefill; below it, prefill governs latency. Every serving system we evaluate lies above the ridge: the official API sits far above it ($P/D = 353$),
\chip{} (Section~\ref{sec:chip}) spans $P/D$ from 15 to 31 across all three
compute-clock settings, and the entire candidate design region in Figure~\ref{fig:roofline-map} (1k--3k\,tok/s decode
by 30k--90k\,tok/s prefill, $P/D$ from 10 to 90) remains decode-bound.
This property holds at the trajectory level as well: per-trajectory $U/O$ has a median of 6.1 on
LIBERO and 4.4 on RoboDojo, with 90th percentiles of 9.7 and
7.0.

Figure~\ref{fig:roofline-map} illustrates the hardware trade-off. Above the ridge, equal-time contours turn nearly
vertical: decode speed dictates latency, and extra prefill compute brings diminishing returns once prefill keeps pace.
Specifically, capping prefill at 20\% of inference time (the 80\% decode line in Figure~\ref{fig:roofline-map})
requires $P \ge 4\,(U/O)\,D$. At a 3k\,tok/s decode target, this translates to about 55k\,tok/s of
prefill on RoboDojo and 71k\,tok/s on LIBERO. A chip for agentic embodiment should therefore devote
its memory bandwidth to decode and size prefill compute only to clear this threshold.

\subsection{Implications for System Design}\label{sec:workload-profile}

Four empirical properties of this workload directly shape our chip and agent design in Section~\ref{sec:method}:
\begin{itemize}
  \item \textbf{Real-time physical latency and strict single-stream dependency.} Unlike software agents such as coding
  assistants, which can run asynchronously in the background and rely on cloud request batching for throughput, a robot
  interacts with the physical world on a strict batch-1 critical path. Calls within an episode are strictly sequential;
  across 1,593 LIBERO episodes, no two calls overlap in time. Batching across requests cannot
  shorten a single robot's wall-clock latency, so dedicated edge hardware must optimize single-stream decode speed and
  memory bandwidth.
  \item \textbf{Bandwidth-bound decode with modest prefill demand.} Because $P/D \gg U/O$ holds with a wide margin,
  single-stream decode speed governs end-to-end latency. Hardware resources should prioritize weight-streaming memory
  bandwidth over peak compute, sizing prefill only to keep pace with decode.
  \item \textbf{Long, append-only contexts with high KV reuse.} Each call spans 158k to
  194k input tokens with over 90\% prefix cache hit rate. The chip must therefore hold a long
  resident KV cache on-device without degrading decode speed as context grows.
  \item \textbf{High call counts with long reasoning outputs.} Trajectories average 37.2 calls on
  LIBERO and 58.8 on RoboDojo, emitting 2,033 to 2,501 tokens
  per call. Even on bandwidth-optimal hardware, total latency scales with output length, motivating an agent tool layer
  that eliminates avoidable decode steps.
\end{itemize}

\section{Method}\label{sec:method}
\subsection{Problem Setting}\label{sec:setting}

\paragraph{The agent.}
We study ORA~\cite{ora2026code}, an open-source agent in which a language model drives the robot by calling tools for
perception, grasp planning, and motion, inspecting tool outputs, and choosing the next step. We keep ORA's evaluation
contract unchanged: the policy sees only public observations (camera images, depth, and robot proprioception) and tool
outputs, never ground-truth scene state. A single action tool changes the physical state, every action passes a safety
supervisor, the environment runs in an isolated process, and only the benchmark's official verifier decides success.
The policy is DeepSeek-V4.1-Flash~\cite{deepseekv41}, an open-weight MoE model run at \emph{low} reasoning effort.

\paragraph{Serving regime.}
Each robot runs a single sequential session. Requests are served one at a time by one device that keeps the session's
prefix KV cache resident across turns so later calls reuse prior context. This is the single-stream, long-context
regime measured in Section~\ref{sec:workload} and targeted jointly by \chip{} (Section~\ref{sec:chip}) and the tool
layer (Section~\ref{sec:tools}).

\subsection{\chip{}: A 3D-Stacked Accelerator for the Workload}\label{sec:chip}

\paragraph{Design goal.}
\chip{} targets single-stream latency for one robot, bounding the time from an observation to the model's complete
reply as profiled in Section~\ref{sec:workload-profile}. Our hypothesis is that many processing elements (PEs), each
streaming weights directly from a dedicated partition of 3D-stacked DRAM above it, can shorten this decode-bound
critical path. Serving multiple independent robots from one chip is left for future work.

\paragraph{From the workload to a specification.}
We first fixed target speeds and derived the resource floor required for DeepSeek-V4.1-Flash~\cite{deepseekv41}.
Pairing a prefill target of 30k, 60k, or 90k\,tok/s with a decode target of 1k, 2k, or 3k\,tok/s exposes a sharp
asymmetry between the two phases, summarized in Table~\ref{tab:spec}:
\begin{itemize}
  \item \textbf{Decode needs bandwidth, not compute.} Every decode step re-reads at least
  12.22\,GB of weights: 5.93\,GB for the active routed and shared experts,
  4.96\,GB for the attention query and output (Q/O) projections, and 1.32\,GB for the vocabulary
  head. Reaching 3k\,tok/s therefore requires 36.6\,TB/s of sustained bandwidth but only
  96\,TOP/s of sustained compute.
  \item \textbf{Prefill needs compute and on-chip reuse.} Reaching 90k\,tok/s in prefill requires
  1,440\,TOP/s, fifteen times the decode compute floor. Its bandwidth demand scales inversely
  with how many input positions reuse each weight read: 50\,TB/s when 256 positions share an
  expert read, dropping to 12.75\,TB/s when 1,024 positions share it. Prefill can trade
  bandwidth for tiling and reuse, whereas single-stream decode cannot.
\end{itemize}
Reaching the 3k\,tok/s decode target with headroom for KV traffic and routing overhead therefore dictates tens of
terabytes per second of sustained memory bandwidth, which directly motivates a 3D-stacked DRAM architecture.

\begin{table}[t]
\centering\footnotesize
\caption{Resources required by the decode targets for ordinary single-stream decode, derived from the weight layout of
DeepSeek-V4.1-Flash. Bandwidth counts the three weight items re-read at every decode step.}
\label{tab:spec}
\begin{tabular}{@{}lrrr@{}}
\toprule
Decode target & 1k\,tok/s & 2k\,tok/s & 3k\,tok/s \\
\midrule
Sustained compute (TOP/s) & 32 & 64 & 96 \\
Sustained bandwidth (TB/s) & 12.2 & 24.4 & 36.6 \\
\bottomrule
\end{tabular}
\end{table}

\begin{figure}[t]
\centering
\includegraphics[width=\linewidth]{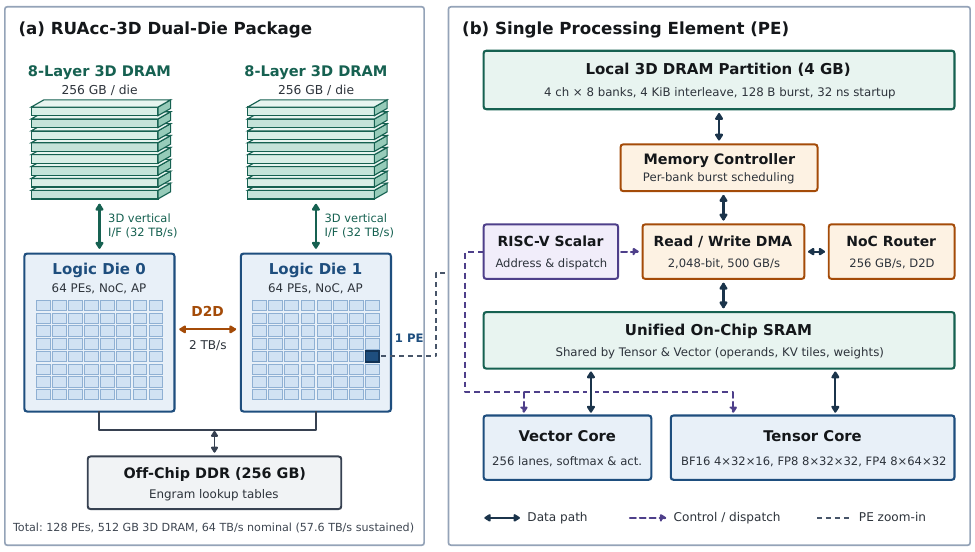}
\caption{Architecture of \chip{}, a dual-die 3D-stacked NPU. (a)~Package overview showing two logic dies, each beneath an
eight-layer 3D DRAM stack and connected to off-chip DDR for Engram tables. (b)~Datapath and control organization of a
single processing element (PE), with unified on-chip SRAM shared by the Tensor and Vector units.}
\label{fig:chip-arch}
\end{figure}

\paragraph{Dual-die 3D-stacked NPU architecture.}
The resulting design packages two logic dies under eight-layer 3D-stacked DRAM, assuming roughly 800\,mm$^2$ per logic
die; Figure~\ref{fig:chip-arch} illustrates the package and per-PE datapath, and Appendix~\ref{app:chip-spec}
(Table~\ref{tab:chip-arch}) lists the complete parameter sheet. Each logic die holds 64 PEs connected to 256\,GB of
stacked DRAM directly above it, giving 128 PEs and 512\,GB of stacked DRAM across the
package. Each die reserves one application processor, and a shared die-to-die (D2D) link connects the two dies at a
2\,TB/s service cap.

Each PE connects to a dedicated 4\,GB local 3D DRAM partition and integrates a Tensor core, a 256-lane
Vector core, a RISC-V Scalar core for addressing and command dispatch, unified on-chip SRAM shared by the Tensor and
Vector units, read and write DMA engines, a memory controller, and a network-on-chip (NoC) router. The Tensor core
executes native per-core per-cycle $M \times K \times N$ matrix shapes of $4 \times 32 \times 16$ in BF16,
$8 \times 32 \times 32$ in FP8, and $8 \times 64 \times 32$ in FP4, where $M$ is the activation row count, $K$ is the
reduction length, and $N$ is the output column count. Each precision mode uses the array exclusively at 2\,FLOP/MAC. At
the default compute-clock frequency of 1.8\,GHz, raw whole-chip peak compute reaches 0.944\,PFLOP/s in
BF16, 3.775\,PFLOP/s in FP8, and 7.55\,PFLOP/s in FP4; at 1.2\,GHz, the corresponding peaks are 0.629,
2.517, and 5.033\,PFLOP/s.

Each PE's memory controller accesses 4 local channels with 8 banks per channel, totaling $128 \times 4 \times 8 =
4{,}096$ banks across the package. Each bank provides a nominal data rate of 15.625\,GB/s, giving
64\,TB/s nominal aggregate bandwidth and 57.6\,TB/s sustained bandwidth at 90\%
efficiency. Each PE's 2,048-bit DMA runs at 1.953125\,GHz for 500\,GB/s theoretical local throughput, and its NoC
router injects at 256\,GB/s. Model weights use NVIDIA's NVFP4 checkpoint~\cite{deepseekv41nvfp4}, whose publisher reports at most
0.347 points of accuracy drop across six evaluations. All 324\,GB of model weights and
the KV cache reside in the 512\,GB stacked DRAM, while the checkpoint's 203\,GB Engram
lookup tables reside in 256\,GB of external DDR. This dual-die, eight-layer 3D-stacked design stays
within practical reticle-area (roughly 800\,mm$^2$ per die) and 3D-integration limits, rather than assuming unbounded
memory scaling. Because single-stream decode is bound by DRAM bandwidth and pushing stacked-memory throughput
substantially higher faces hard packaging, interconnect-density, and thermal constraints, further end-to-end speedup
beyond this bandwidth ceiling can come from reducing decode steps on the agent side (Section~\ref{sec:tools}).

\paragraph{Kernel optimizations and execution mapping.}
Sustaining high hardware utilization across both compute-bound prefill and bandwidth-bound decode requires co-designed
kernels that overlap Tensor, Vector, and DMA engines. Within each issue slot, a PE's Tensor core executes one matrix
mode while its Vector unit concurrently runs ready softmax or activation work and its DMA prefetches the next tile;
different PEs execute independent operations in parallel.

\begin{itemize}
  \item \textbf{Prefill and vision kernels.} Sparse attention tiles KV fetch, QK multiplication, online softmax, and PV
  accumulation so intermediate tensors stay resident in on-chip SRAM. Adjacent language prefill chunks interleave
  across engines, mapping Q/KV/O projections to the Tensor core and exponentiation or normalization to the Vector core.
  For MoE layers with replicated experts, dispatch and combine stay local within each die while tiling across tokens to
  reuse NVFP4 weights. For the shorter rear 20-layer decoder tail, the scheduler issues per-bank weight prefetches as
  soon as on-chip buffer space frees up, hiding DRAM latency behind compute. On the multimodal path, tiled pipelining
  and operator fusion overlap vision attention and projection stages rather than serializing them.
  \item \textbf{Decode kernels.} Because single-stream decode cannot amortize weight reads across a large batch,
  experts are sharded across all 128 PEs so every PE streams its slice directly from its local 3D DRAM
  partition. The decode path combines compact weight packing, input-reordered and sharded-broadcast FP8 projections,
  burst-level per-bank streaming of routed expert weights, and SRAM-resident tiled KV. As Section~\ref{sec:res-chip}
  shows, these kernels sustain over 94\% BF16 utilization on prefill attention, 96\% Tensor utilization on fused vision
  encoding, and over 96\% of sustained DRAM bandwidth on decode expert projections.
\end{itemize}

\paragraph{Three compute-clock settings.}
Because decode requires little compute, we evaluate \chip{} across three compute-clock settings (1.8, 1.2, and
0.6\,GHz). We scale the compute-domain clock frequency for the Tensor, Vector, and Scalar units while keeping on-chip
SRAM, DMA ports, and 3D-stacked DRAM at full speed. Each setting uses one frozen weight layout for both prefill and
decode, with no layout switching within a request, and provisions 16 KV replicas to cover the longest
context in our trajectories. On a cold 4K text request, single-stream decode runs at 3,349,
3,252, and 2,864\,tok/s across the 1.8, 1.2, and 0.6\,GHz settings, while prefill runs at
99,289, 76,715, and 42,150\,tok/s. Unless stated otherwise, results use the default
compute-clock frequency of 1.8\,GHz.

\paragraph{Architectural simulator and modeling scope.}
All chip timings come from our operator-level discrete-event simulator. It models text and visual inputs, cached prefix
reuse, cold prefill over the first 20 causal layers and trailing 128 positions of the rear 20 decoder layers,
autoregressive decode, and speculative decoding. Each operator expands into issuable
compute and data-movement tasks; the scheduler tracks producer completion, engine availability, on-chip SRAM capacity
and contention, and finite command or request credits across five hardware layers detailed in
Appendix~\ref{app:chip-spec} (Table~\ref{tab:sim}). The per-bank 3D DRAM service rate of 15.625\,GB/s nominal, or
8.192\,ns per 128\,B burst, scaled by 90\% sustained efficiency absorbs bank clock and effective bus width into one
throughput parameter.

Every simulation run logs hardware parameters, tiling, layout, request settings, routing seeds, and operator counts,
and reconciles backbone matrix work item-by-item against an independent workload ledger. Modeling fidelity stops at
architectural discrete events and fine-grained issue timing for selected kernels; the simulator does not model the full
RISC-V instruction set or pipeline, cycle-by-cycle DRAM row commands and refresh, or flit-level NoC arbitration. All
hardware timings reported in this work are therefore pre-silicon architectural projections.

\subsection{A Stateless Tool Layer for Decode Reduction}\label{sec:tools}

Decode remains the dominant phase on \chip{} (Section~\ref{sec:res-chip}). Reducing the tokens the model generates
therefore offers a direct way to speed up episodes further without sacrificing task success. Original trajectories show two primary
sources of avoidable token consumption: estimating 3D geometry in text, such as handle locations, grasp orientations,
and arm reachability, and recovering from failed actions through repeated retries.

\begin{figure}[t]
\centering
\includegraphics[width=\linewidth]{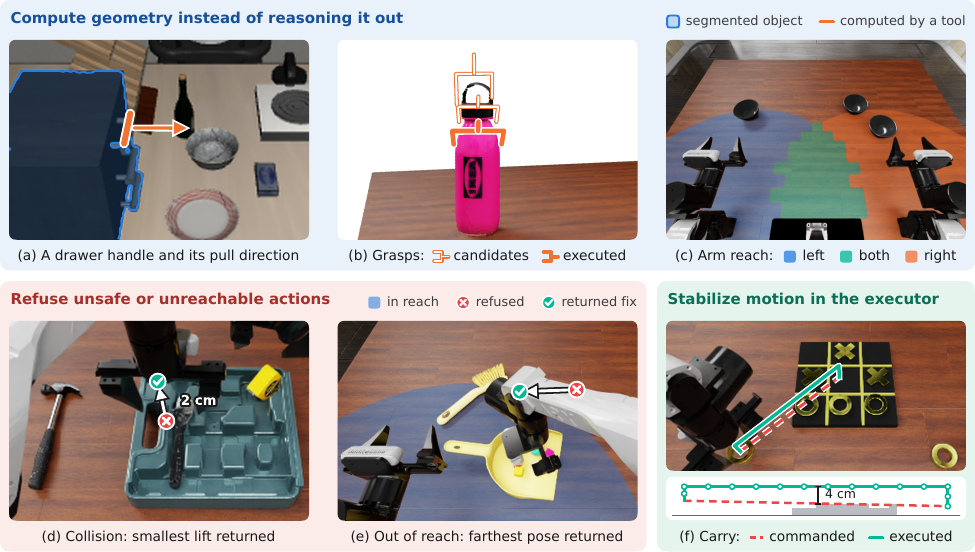}
\caption{Overview of the stateless tool layer, organized around three design principles. Top: computing geometry
directly from public RGB-D observations and kinematics, including (a)~part segmentation and pull axes, (b)~constrained
grasp candidates, and (c)~dual-arm reachability regions. Bottom left: refusing invalid commands before execution with
actionable fixes for (d)~observed collisions and (e)~out-of-reach targets. Bottom right: (f)~stabilizing held
transport inside the executor via segmented straight paths and depth-aware obstacle clearance at zero token cost.}
\label{fig:tools}
\end{figure}

Our tool layer moves geometric computation and action validation from text reasoning into the harness. Unlike
self-evolving agents that accumulate task-specific experience across trials, this layer is general and stateless
across episodes. It relies exclusively on public RGB-D observations, robot proprioception, and the robot's own
kinematic model, with no access to privileged simulator state. Three design principles guide the layer
(Figure~\ref{fig:tools}); Table~\ref{tab:tool-diff} and Appendix~\ref{app:tools} detail the exact additions relative to
original ORA.

\paragraph{Compute geometry instead of reasoning it out.}
Quantities determined by depth observations and robot kinematics should be computed directly by tools rather than
approximated in text (Figure~\ref{fig:tools}a--c). Direct computation is more accurate than mental arithmetic and
consumes no decode tokens. Our perception and planning tools extract task-agnostic surface and part geometry from
public depth, including surface normals and protruding handles. They also generate grasp candidates constrained by the
gripper's geometry, such as pinching along a container rim or approaching a standing object from the side. In dual-arm
manipulation, where a single arm often cannot reach across the full workspace, a reachability query reports which arm
can reach a target and where the two arms share a handover region.

\paragraph{Refuse unsafe or unreachable actions before execution.}
Discovering a collision or kinematic limit through execution wastes a full interaction round. Before any motion
reaches the controller, the harness checks the target against an \emph{observed collision world} built from public
depth and against the robot's inverse kinematics (Figure~\ref{fig:tools}d--e). Commands that would drive the hand, arm,
or held object into an observed surface, or toward an unreachable pose, are refused before the robot moves. Each
refusal returns a concrete correction, such as the smallest clearance shift or the nearest reachable pose, so the model
can revise its command in one turn rather than by trial and error. Candidate grasps are similarly screened and ranked by
reachability and wrist-joint margin before presentation. In physical environments, pre-execution refusal yields an
additional benefit: it prevents actions from disturbing the scene into hard-to-recover states. Avoiding a knocked-over
object is far cheaper than spending multiple reasoning turns to upright it or failing the episode altogether.

\paragraph{Handle low-level motion stability in the executor.}
Reliable manipulation requires respecting basic contact physics: moving a held object too far in one step risks
slippage, sweeping the gripper sideways immediately after release can disturb the placed object, and straight transfer
paths can clip obstacles on the table. Managing these low-level mechanics through a language model adds unnecessary
calls and reasoning tokens. We instead enforce three general motion rules inside the executor, transparent to the model
and at zero token cost (Figure~\ref{fig:tools}f): held motions are segmented into short steps, the gripper retreats
along its approach axis after release, and transport trajectories lift over obstacles observed in depth.

Both benchmarks share the same core tool interface and follow these three principles. Differences in the active modules
reflect the robot embodiment and its underlying controller rather than task-specific tuning. On the single-arm
LIBERO-Pro benchmark, where the base controller already includes motion planning, adding the observed collision world
and part geometry touches only 3 of the 18 tools and leaves the system prompt
byte-identical. On the dual-arm RoboDojo benchmark, where the base controller performs direct joint interpolation
without scene collision checking, the harness additionally enables dual-arm reachability queries, pre-execution IK
refusal, and the executor stability rules.

\section{Results}\label{sec:results}
\subsection{Experimental Setup and Metrics}\label{sec:setup}

\paragraph{Benchmarks and runs.}
On \textbf{LIBERO-Pro}~\cite{liberopro}, following ORA~\cite{ora2026code}, we evaluate the eight suites formed by the
four base LIBERO suites (\texttt{spatial}, \texttt{object}, \texttt{goal}, and \texttt{10}) under two perturbation
settings (\texttt{task} and \texttt{swap}). We run ten tasks per suite across seeds 0--9 once per agent
(800 matched pairs). On \textbf{RoboDojo}~\cite{robodojo}, we evaluate 42 tasks across three seeds and two layouts, retaining all matched
episodes with valid runs on both agents (Appendix~\ref{app:measurement}). In every comparison, both agents use the same
DeepSeek-V4.1-Flash model, low reasoning effort, call budget, and request parameters.

\paragraph{Metrics.}
Every generated token costs one decode step, so the output tokens of a call equal its \emph{decode steps}. The
\emph{critical path} of an episode consists of the decode steps the robot must wait for: all output tokens under
single-sample control, and only the adopted reply's tokens under racing (Section~\ref{sec:res-racing}). Failed episodes
consume substantial time as well: on LIBERO-Pro, failures last 4.3$\times$ longer than successes and
account for 47\% of total time; on RoboDojo, they account for 94\%
(Figure~\ref{fig:profile}). We therefore divide total cost across all episodes, including failures, by the number of
successes in the same batch:
\begin{equation}\label{eq:per-success}
  \text{per success} \;=\; \frac{\text{total over all episodes}}{\text{number of successes}}
  \;=\; \frac{\text{per episode}}{\text{success rate}}.
\end{equation}
Measuring cost per success prevents trivial metric hacking: an agent that terminates early spends few tokens per
episode, yet drives cost per success sharply upward. A method lowers this metric only by spending fewer tokens per
episode without harming success or by succeeding more often, and we report both factors. Decode steps on the critical
path per success characterize the agent independently of hardware, while inference time per success on \chip{} captures
both prefill and decode. Host-side tool computation and physical execution are reported separately.

\paragraph{From calls to chip time.}
We replay all recorded model calls in our architectural simulator using each call's input, cached
prefix, and output token counts. Simulating every call token by token would take days, so we tabulate the simulator
over 360 grid points across the three compute-clock settings: time to first token over cached and uncached
input lengths, and time per output token over contexts from 4K to 640K. Each call's chip latency is then its time to
first token plus $(\text{output} - 1)$ times the per-token decode time at its mid-context. Two validation checks
confirm lookup accuracy: full token-by-token simulation of 24 complete calls matches the tabulated total
within 0.2\% (worst single-call error 1.6\%), and replacing synthetic expert routing with the
actual routes selected by DeepSeek-V4.1-Flash across 76 calls leaves decode speed unchanged at
3,336\,tok/s.

\subsection{Hardware Speedup on \chip{}}\label{sec:res-chip}

To isolate the hardware contribution, we first replay the original agent's trajectories unchanged on \chip{} at its
default compute-clock frequency of 1.8\,GHz.

\paragraph{Near-20$\times$ speedup from single-stream decode and local serving.}
Serving identical trajectories on \chip{} cuts inference time per success from 634.1\,s to
32.6\,s on LIBERO, a 19.46$\times$ speedup, and from 9,476.6\,s to
484.0\,s on RoboDojo, a 19.58$\times$ speedup (Figure~\ref{fig:waterfall};
Table~\ref{tab:main}). Two factors drive this gain: single-stream decode rises from 170 to roughly
3,333\,tok/s, and local execution eliminates the official API's 2.0\,s fixed overhead per
call.

\begin{figure}[t]
\centering
\includegraphics[width=\linewidth]{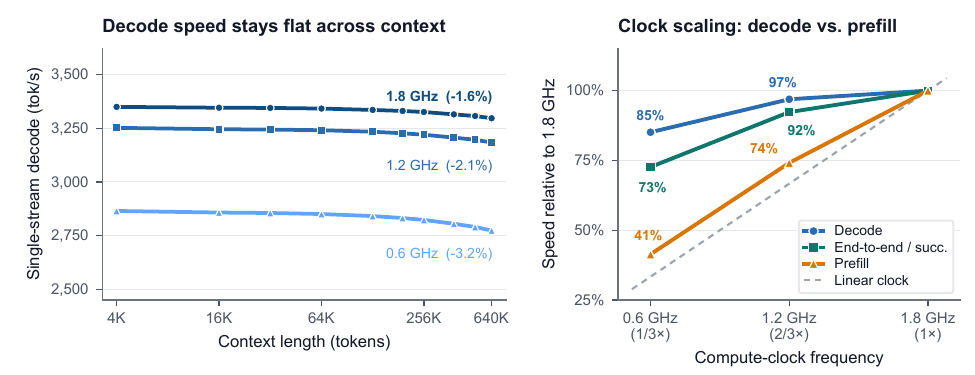}
\caption{Left: single-stream decode speed on \chip{} across context lengths (4K--640K) at three compute-clock settings
(1.8, 1.2, and 0.6\,GHz); throughput drops by at most 3.2\% over the full range. Right: relative decode, prefill, and
end-to-end speed per success versus compute-clock frequency (normalized to 1.8\,GHz) on original ORA LIBERO calls,
alongside a dashed linear clock-scaling reference. Compute-bound prefill tracks frequency linearly, whereas
bandwidth-bound decode and end-to-end speed stay high.}
\label{fig:chip-context}
\end{figure}

\paragraph{Four lines of evidence show DRAM bandwidth governs single-stream speed.}
Four results confirm that single-stream embodied inference on \chip{} is bound by 3D-stacked DRAM bandwidth rather than
peak compute:
\begin{enumerate}
  \item \textbf{Per-token DRAM traffic.} Each decoded token moves about 13.45\,GB through the 3D-stacked
  DRAM, including 4.78\,GB of routed-expert weights. At 1.8\,GHz, \chip{} sustains
  45\,TB/s of whole-step DRAM traffic, with routed-expert layers consuming 91\% of
  the 57.6\,TB/s sustained bandwidth cap. We are not aware of a single-package edge accelerator that
  sustains tens of terabytes per second for a single decode stream without multi-chip scale-out.
  \item \textbf{Compute-clock scaling.} Lowering the compute-clock frequency barely slows the workload
  (Figure~\ref{fig:chip-context}, right; Table~\ref{tab:clocks}). Cutting frequency to two thirds at 1.2\,GHz preserves
  97\% of effective decode speed, and cutting it to one third at 0.6\,GHz still preserves
  85\%, whereas compute-bound prefill drops to 74\% and 41\%.
  Because decode dominates, end-to-end time per success grows by only +8\% on LIBERO and
  +7\% on RoboDojo at 1.2\,GHz, and by +38\% and +34\% at
  0.6\,GHz, where decode still takes 71.5\% and 76.4\% of inference time.
  \item \textbf{Context-length invariance.} Long agent histories do not degrade decode throughput
  (Figure~\ref{fig:chip-context}, left). Single-stream decode runs at 3,349\,tok/s at 4K context and
  maintains 3,296\,tok/s at 640K, covering the longest trajectories in both benchmarks. Because
  DeepSeek-V4.1-Flash's compressed sparse attention keeps per-step KV traffic small relative to the constant weight
  reads, per-token latency stays nearly flat across context lengths.
  \item \textbf{Weight-layout sensitivity.} Across three reference layouts on the same hardware
  (Table~\ref{tab:layouts}), sharding each expert over 128, 32, or 8 cores
  changes prefill speed by only 5\% while changing decode speed by 1.5$\times$. On
  our trajectories, the decode-first layout runs 1.4$\times$ faster per success than the
  prefill-first layout. Our main 1.8\,GHz deployment builds on this decode-first layout (3,044\,tok/s)
  with 46 decode optimizations to reach 3,349\,tok/s on a cold 4K request, while
  prefill reaches 99,289\,tok/s.
\end{enumerate}

\begin{figure}[t]
\centering
\includegraphics[width=\linewidth]{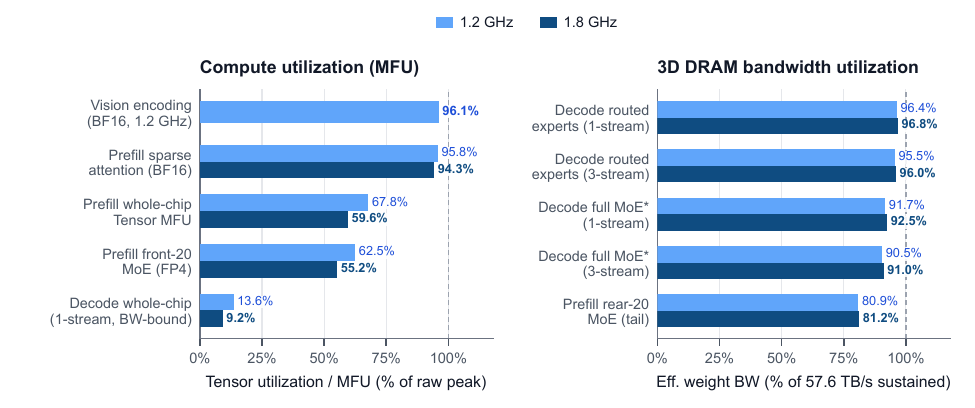}
\caption{Kernel-level utilization on \chip{} for a cold 4K request under the same frozen weight layout. Left: compute
utilization (Tensor MFU as a percentage of raw peak) across vision encoding (1.2\,GHz), prefill, and single-stream
decode. Right: effective 3D DRAM weight-bandwidth utilization normalized to the 57.6\,TB/s sustained
cap; *full MoE includes dispatch, shared experts, and combine. Complete metrics appear in Table~\ref{tab:kernels}
(Appendix~\ref{app:chip-spec}).}
\label{fig:chip-kernels}
\end{figure}

\paragraph{Prefill and decode kernel efficiency.}
Achieving these speeds requires keeping the Tensor array and the 3D-stacked DRAM close to their hardware ceilings in
their respective bottleneck windows (Figure~\ref{fig:chip-kernels}; complete breakdown in Table~\ref{tab:kernels},
Appendix~\ref{app:chip-spec}). On a cold 4K text request under the same frozen deployment, compute-bound prefill
reaches 67.8\% whole-chip Tensor MFU at 1.2\,GHz and 59.6\% at 1.8\,GHz, with language sparse attention reaching
95.75\% and 94.26\% of raw BF16 peak. In a regular-shape cold-weight microbenchmark with 128 rows per expert at
1.8\,GHz, NVFP4 gate/up and down projections reach 90.16\% and 90.26\% of raw FP4 peak. In full 4K prefill, uneven
token routing across experts and the 128-token rear decoder tail lower whole-network MoE compute utilization to 62.52\%
at 1.2\,GHz and 55.21\% at 1.8\,GHz in the front 20 layers, while the rear 20 layers sustain 80.89\% and 81.20\%
effective weight bandwidth; cross-die MoE dispatch and combine at 1.2\,GHz move 1.14\,GB and 1.69\,GB over 1.08\,ms and
1.51\,ms of cumulative issue-to-complete time, overlapping with compute. On the multimodal path (4,096 tokens with four
images at 1.2\,GHz), tiled pipelining and operator fusion cut per-image vision encoding and projection from 15.04\,ms
under serial scheduling to 10.43\,ms at identical BF16 work, lifting vision Tensor utilization from 66.65\% to 96.12\%
and vision attention utilization to 96.84\%.

During decode, whole-chip Tensor MFU is inherently low at 9.2\% for one stream and 8.0\% for three streams at 1.8\,GHz
because small matrices require padding and weights are not reused across large batches. Conversely, routed-expert
projections reach 96.80\% and 96.02\% of sustained DRAM bandwidth at 1.8\,GHz, and still sustain 92.48\% and 91.02\%
when expanding the window to include dispatch, shared experts, and combine. Together, these compute and bandwidth
figures confirm that our kernels approach the hardware ceiling within their respective bottleneck windows.

\paragraph{Secondary overheads and accounting caveats.}
Three boundaries clarify how to read these numbers. First, \textbf{vision encoding overhead is negligible}: camera and
tool images enter the language model as input tokens whose prefill cost is already counted, while the vision encoder
itself (2.27\,ms per camera image and 7.20\,ms per larger tool image at 1.8\,GHz) adds only
1.2\% to 1.6\% of total chip time, never exceeding 3.2\% even at 0.6\,GHz
where it slows by 2.6 to 3.0$\times$. Including vision encoding shifts our agent's time
per success slightly, from 28.6\,s to 29.0\,s on LIBERO and from
167.9\,s to 170.6\,s on RoboDojo; main tables exclude it to keep a strict token-level
baseline against the official API. Second, \textbf{utilization denominators differ by scope}: whole-chip Tensor MFU
sums ideal per-precision array times over the full wall-clock phase (including communication and stalls), whereas
kernel effective weight-bandwidth utilization (96.80\% routed-expert; 91.02\%--92.48\% full MoE) divides logical weight
and scale bytes by the MoE execution window and the 57.6\,TB/s cap, and whole-step DRAM throughput
(45\,TB/s) averages all physical 3D DRAM traffic across the entire decode step (including attention,
norms, and control). Third, \textbf{power and thermal modeling remain separate}: without a calibrated power model, we
express clock scaling as a break-even threshold, which saves energy per success whenever average chip power drops below
0.92 to 0.93 of full-frequency power at 1.2\,GHz, or below 0.73 to
0.75 at 0.6\,GHz.

\paragraph{Why hardware alone leaves decode dominant.}
Even after a near-20$\times$ hardware speedup with kernels approaching the 3D DRAM bandwidth ceiling, decode still
accounts for 84\% of \chip{} inference time on LIBERO and 87\% on RoboDojo.
\chip{}'s effective prefill-to-decode ratio (31 on LIBERO and 30 on
RoboDojo) remains far above the workload ridge of 5.9 and 4.6 from
Condition~\eqref{eq:condition}. Inference time therefore continues to scale almost linearly with decode steps, so reducing the
number of tokens generated per success can drive further end-to-end speedup, which the tool layer targets next
(Section~\ref{sec:res-tools}).

\subsection{The Tool Layer}\label{sec:res-tools}

The tool layer reduces decode steps per success on both benchmarks through two complementary mechanisms
(Tables~\ref{tab:libero-main} and~\ref{tab:robodojo-main}). On LIBERO, where the original agent already succeeds on
most tasks, gains come from lower token consumption per episode. On the harder dual-arm RoboDojo benchmark, gains come
primarily from preventing episode-ending mistakes and nearly tripling the success count. Because chip latency tracks
decode steps closely, the chip-time ratios match the decode-step ratios to two decimal places on both benchmarks.

\begin{table}[t]
\centering\footnotesize
\setlength{\tabcolsep}{3.5pt}
\caption{LIBERO-Pro results across all eight Task (T) and Swap (S) perturbation suites (success rate in \%), alongside
per-success decode steps and single-stream chip time (1.8\,GHz) for our controlled comparison. External baselines are
quoted under their published evaluation protocols; Harness VLA uses seed~0 to build task-specific memory.}
\label{tab:libero-main}
\resizebox{\linewidth}{!}{%
\begin{tabular}{@{}lrrrrrrrrrrr@{}}
\toprule
 & \multicolumn{2}{c}{Spatial} & \multicolumn{2}{c}{Object} & \multicolumn{2}{c}{Goal} & \multicolumn{2}{c}{LIBERO-10} & Overall & Decode & Chip \\
\cmidrule(lr){2-3}\cmidrule(lr){4-5}\cmidrule(lr){6-7}\cmidrule(lr){8-9}
Method & T & S & T & S & T & S & T & S & SR & / succ. & (s/succ.) \\
\midrule
$\pi_{0.5}$~\cite{black2025pi05,ora2026code} & 1.0 & 20.0 & 1.0 & 17.0 & 2.0 & 38.0 & 1.0 & 8.0 & 11.0 & -- & -- \\
$\pi\text{RLinf}$~\cite{harnessvla} & 42.0 & 59.0 & 71.0 & 78.0 & 45.0 & 42.0 & 49.0 & 14.0 & 50.0 & -- & -- \\
Harness VLA\mtag{GPT-5.5, xhigh}~\cite{harnessvla} & 81.0 & 69.0 & 94.0 & 91.0 & 75.0 & 66.0 & 52.0 & 49.0 & 72.1 & -- & -- \\
Harness VLA\mtag{Opus-4.7, max}~\cite{harnessvla} & 94.0 & 80.0 & 88.0 & 90.0 & 87.0 & 87.0 & 71.0 & 62.0 & 82.4 & -- & -- \\
OpenRUA\mtag{Opus-5, high}~\cite{openrua2026} & 100.0 & 98.0 & 97.0 & 98.0 & 79.0 & 79.0 & 65.0 & 80.0 & 87.0 & -- & -- \\
\midrule
\multicolumn{12}{@{}l}{\emph{Controlled comparison (DeepSeek-V4.1-Flash, low effort)}} \\
ORA (Original) & 100.0 & 92.0
  & 96.0 & 96.0
  & 83.0 & 80.0
  & 54.0 & 63.0
  & 83.0 & 91.0k & 32.6 \\
\textbf{ORA + Tool Layer (Ours)} & 97.0 & 96.0
  & 96.0 & 92.0
  & 80.0 & 83.0
  & 68.0 & 70.0
  & \textbf{85.3} & \textbf{79.0k} & \textbf{28.6} \\
\bottomrule
\end{tabular}%
}
\end{table}

\begin{table}[t]
\centering\footnotesize
\setlength{\tabcolsep}{3.5pt}
\caption{RoboDojo results across all five capability dimensions (leaderboard SR\%/Score), alongside per-success
decode steps and single-stream chip time (1.8\,GHz). External rows are quoted from
their published reports. uni-robot-agent uses max reasoning effort.}
\label{tab:robodojo-main}
\resizebox{\linewidth}{!}{%
\begin{tabular}{@{}lrrrrrrrr@{}}
\toprule
Method (Harness\mtag{Model}) & Gen. & Prec. & Long. & Mem. & Open & Overall & Decode & Chip \\
 & & & & & & (SR/Score) & / succ. & (s/succ.) \\
\midrule
RoboProbe\mtag{DeepSeek-Flash}~\cite{roboprobe2026} & -- & -- & -- & -- & -- & 1.9/3.0 & -- & -- \\
RoboProbe\mtag{GPT-6 Astra}~\cite{roboprobe2026} & 30.5/33.4 & 4.0/12.7 & 8.3/21.5 & 38.7/43.0 & 31.0/34.4 & 22.5/29.0 & -- & -- \\
uni-robot-agent\mtag{DeepSeek-V4.1-Flash}~\cite{uniroboagent} & 16.7/20.4 & 6.3/16.3 & 4.2/14.8 & 36.1/38.3 & 43.8/45.8 & 21.4/27.1 & -- & -- \\
uni-robot-agent + depth\mtag{DeepSeek-V4.1-Flash}~\cite{uniroboagent} & 18.1/21.9 & 12.5/19.8 & 10.4/25.3 & 41.7/45.6 & 37.5/38.5 & 24.0/30.2 & -- & -- \\
\midrule
\multicolumn{9}{@{}l}{\emph{Controlled comparison (DeepSeek-V4.1-Flash, low effort)}} \\
ORA (Original) & 8.3/10.4
  & 2.1/8.0
  & 2.1/9.6
  & 22.2/23.3
  & 20.8/23.1
  & 11.1/14.9 & 1,402k & 484.0 \\
\textbf{ORA + Tool Layer (Ours)} & 31.9/35.1
  & 12.5/21.5
  & 18.8/26.6
  & 44.4/47.5
  & 39.6/42.1
  & \textbf{29.4/34.5} & \textbf{486k} & \textbf{167.9} \\
\bottomrule
\end{tabular}%
}
\end{table}

\paragraph{LIBERO: fewer rounds of reasoning.}
Across all 800 pairs, our agent reaches 85.3\% overall success (682 of 800
episodes), up from 83.0\% (664) for original ORA, while cutting decode steps per success from
91.0k to 79.0k ($-$13\%) and chip time per success from
32.6\,s to 28.6\,s (Table~\ref{tab:libero-main}). Even with an open-weight model
at low reasoning effort and no cross-episode memory, this success rate exceeds end-to-end VLA baselines and
memory-augmented proprietary harnesses such as Harness VLA, and approaches high-effort frontier coding agents. The
largest success gains appear on the long-horizon LIBERO-10 suites, rising from 54\% to
68\% on Task and from 63\% to 70\% on
Swap.

Because the original agent already solves most LIBERO tasks, the token reduction comes mainly from shorter episodes.
Across the 616 pairs where both agents succeed, our agent lowers per-episode output from
43.4k to 37.4k tokens, a $-$14\% reduction. Breaking down this
saving shows that output length per call barely changes, from 1,704 to 1,660
tokens, whereas calls per episode fall from 25.4 to 22.5. The tool layer does
not truncate individual reasoning steps; instead, providing part geometry and refusing colliding targets before
execution eliminates entire recovery rounds (per-suite token breakdowns appear in Appendix~\ref{app:libero}). One
boundary case remains: on tight-clearance tasks involving drawers, baskets, and shelves, the observed collision world
occasionally refuses valid near-surface targets. Across the 11 tasks with frequent refusals, the
net success change is $-$1, compared to +16 across the remaining 59
tasks.

\paragraph{RoboDojo: preventing failures and halving cost on matched successes.}
On the harder dual-arm benchmark, total successes jump 2.81$\times$, from 26 to
73, raising the raw success rate from 10\% to 29\%. In 51
matched episodes only our agent succeeds, compared to 4 for the original. Under the official
leaderboard aggregation, overall success and score climb from 11.1 / 14.9 to
29.4 / 34.5, surpassing published results for RoboProbe (DeepSeek-Flash and
GPT-6 Astra) and uni-robot-agent (DeepSeek-V4.1-Flash) (Table~\ref{tab:robodojo-main}). Gains are broad across all five
capability dimensions, with Precision rising from 2.1\% to
12.5\% and Long-Horizon from 2.1\% to
18.8\%. Because per-episode token volume stays nearly flat at 147k
versus 143k, decode steps per success fall to 0.35 of the original
(1,402k to 486k), and chip time per success falls to 0.347
(484.0\,s to 167.9\,s). The efficiency gain is not solely an artifact of higher
success: on the 22 episodes where both agents succeed, our agent cuts per-episode output in half, from
79k to 39k tokens, using fewer tokens in 17 of the
22 cases.

\paragraph{Direct evidence on grasping: tools outperform mental arithmetic.}
Grasping behavior inside the original agent's own trajectories offers direct micro-level evidence for offloading
geometry. In those runs, the model sometimes invokes the grasp tool and sometimes computes a grasp pose directly in
text. Tool-computed grasps succeed 92\% of the time across 541
attempts, whereas self-computed grasps succeed only 71\% of the time across
322 attempts. Counting all output tokens spent before each grasp, a successful grasp costs
28.5k tokens with the tool versus 43.9k tokens without it. Across the
32 tasks where the model tried both strategies, the tool outperformed self-computation on
19 tasks, tied on 5, and lost on 8. Although this
comparison is observational, since the model often falls back to manual calculation after a tool fails, it aligns with
the end-to-end shift: with our tool layer, the model delegates 86\% of its grasps to tools, up
from 63\%.

\paragraph{Host-side tool overhead.}
Offloading geometric computation shifts work from LLM decode to the host CPU and local perception GPU. On LIBERO,
shorter episodes reduce host tool and context time per successful episode from 16.4\,s to
10.2\,s. On RoboDojo, richer grasp planning and reachability checks increase host tool time per episode
from 0.49 to 1.78 minutes. While minor compared to cloud API
latency, this host overhead becomes comparable to inference time once the chip accelerates decode by an order of
magnitude. Host times are reported separately here, and we discuss overlapping tool execution with inference in
Section~\ref{sec:discussion}.

\subsection{\chip{} and Tool Layer Together}\label{sec:res-combined}

\begin{figure}[t]
\centering
\includegraphics[width=\linewidth]{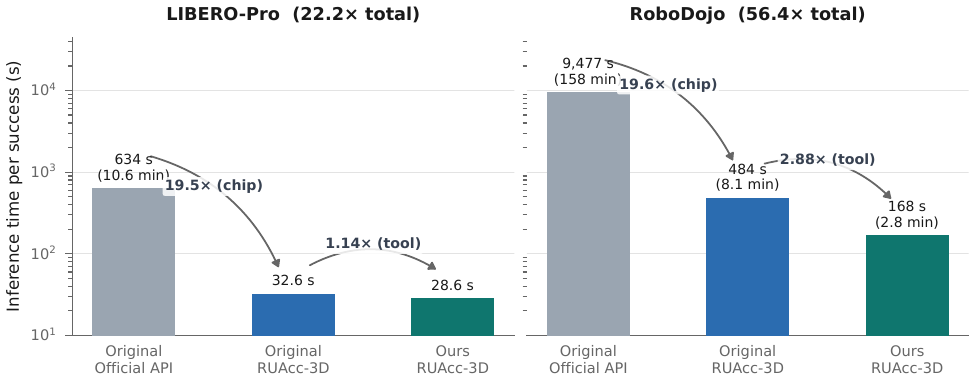}
\caption{Inference time per success on a logarithmic scale, progressing from original ORA on the official API to
original ORA on \chip{} and to our agent on \chip{} (1.8\,GHz, single stream). Arrows annotate the step speedup
between consecutive stages, and panel titles report the total multiplicative speedup.}
\label{fig:waterfall}
\end{figure}

Combining \chip{} and the tool layer delivers multiplicative speedups that bring agentic embodiment from hours down to
minutes (Figure~\ref{fig:waterfall}; complete breakdown in Table~\ref{tab:main}, Appendix~\ref{app:chip}). On RoboDojo,
inference time per success drops from 9,476.6\,s on the official API to 167.9\,s, a total
speedup of 56.4$\times$. This decomposes into 19.58$\times$ from \chip{} and
2.88$\times$ from the tool layer. The tool-layer speedup stems almost entirely from the
2.81$\times$ increase in successes, while per-episode inference time on \chip{} stays essentially unchanged,
moving from 50.7\,s to 49.4\,s (down from 993.5\,s on the official
API). On LIBERO, inference time per success falls from 634.1\,s to 28.6\,s, a
22.2$\times$ total speedup composed of 19.46$\times$ from \chip{} and
1.14$\times$ from the tool layer, while per-episode inference time drops from 526.3\,s to
24.4\,s.

The two gains compound cleanly because they act on orthogonal factors of the same decode bottleneck: \chip{} lowers
the latency of each decode step, and the tool layer reduces the number of decode steps required per success. Even after
both optimizations, decode still accounts for 83\% of inference time on LIBERO and
87\% on RoboDojo. Future speedups will therefore continue to hinge on either accelerating each
single-stream decode step further or eliminating more unnecessary reasoning tokens.

\subsection{Discussion: Racing the Decode}\label{sec:res-racing}

Racing explores a complementary co-design question: can parallel sampling shorten a robot's critical path without
altering the agent's policy? On each call, the serving system launches $K$ parallel replies sharing one prefill and
decodes them in lockstep. The first branch to produce a valid tool call is adopted and the remaining branches are
cancelled. Because all branches advance at one token per step, the winning branch is always the shortest. Unlike
best-of-$N$ sampling or self-consistency~\cite{wang2023selfconsistency}, racing never waits for slower branches. Its
practical payoff, however, hinges entirely on how the underlying hardware serves concurrent decode streams.

\begin{figure}[t]
\centering
\includegraphics[width=\linewidth]{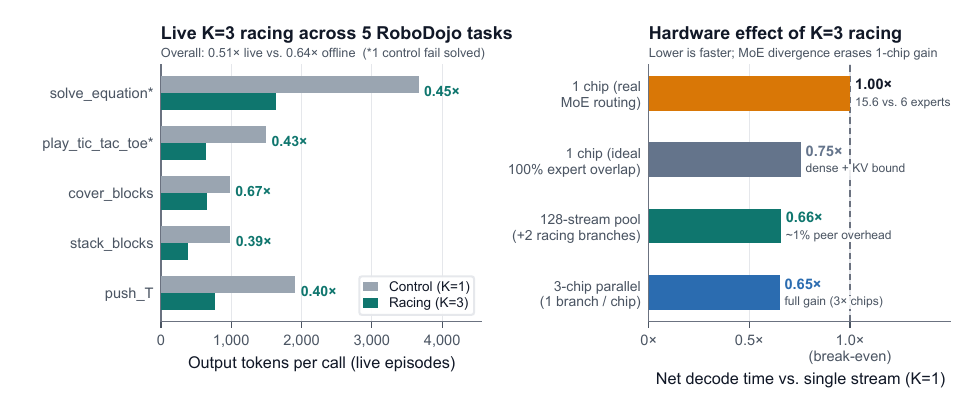}
\caption{Left: live $K = 3$ racing versus single-sample control across five RoboDojo tasks (10 paired episodes); racing
cuts output tokens per call on every task and compounds beyond offline replay on the same five tasks (0.51$\times$ live
versus 0.64$\times$ offline) while solving both cells where control failed (marked with *). Right: net $K = 3$ decode
time relative to a single stream across hardware deployments (using the full RoboDojo offline baseline of
0.65$\times$); sparse MoE expert divergence erases the gain on one chip (1.00$\times$), whereas a 128-stream cloud pool
(0.66$\times$) or three parallel chips (0.65$\times$) recovers it.}
\label{fig:racing}
\end{figure}

\paragraph{At the token level, racing shortens replies and compounds across closed-loop turns.}
We evaluate racing both offline across recorded calls and end-to-end in live closed-loop episodes
(Figure~\ref{fig:racing}; full offline $K$-sweep in Table~\ref{tab:racing-k}, Appendix~\ref{app:racing}). In offline
replay, where every call sees the fixed un-raced original history, resending sampled calls and taking the shortest
reply in each subset of size $K = 3$ reduces adopted reply length to 0.65 of a single reply on
RoboDojo and 0.59 on LIBERO, while all three branches together decode
1.95$\times$ and 1.78$\times$ as many tokens. Both tool-choice consistency and
single-step execution checks show that adopting the shortest reply matches the quality of a random single sample,
staying well within the model's natural sampling variation (Appendix~\ref{app:racing}).

To test whether these per-call savings hold when earlier choices alter subsequent observations and context, we run
10 matched RoboDojo episode pairs across five core tasks spanning spatial precision, multi-step
occlusion, and symbolic reasoning: \texttt{push\_T}, \texttt{stack\_blocks}, \texttt{cover\_blocks},
\texttt{solve\_equation}, and \texttt{play\_tic\_tac\_toe} (two seed--layout cells each; Figure~\ref{fig:racing}, left).
Across all 10 pairs, $K = 3$ racing succeeds in 10 of 10
episodes versus 8 of 10 for single-sample control, solving both cells
where control failed (\texttt{solve\_equation} and \texttt{play\_tic\_tac\_toe}). Total call count
(0.78 of control) stays within normal rerun variation (1.28), while output per call
drops on every task (from 0.39$\times$ to 0.67$\times$) and reaches 0.51 of control overall (0.56$\times$
across the eight pairs where both arms succeed).

End-to-end racing saves more tokens per call than offline replay (0.51$\times$ live versus 0.64$\times$ offline on the
same five tasks) because closed-loop context compounds the shortening effect. On the first call of each episode, where
both arms share identical initial context, racing outputs 0.56$\times$ of control, consistent with offline replay. From
the second turn onward, shorter winning replies enter the conversation history and condition later turns to remain
concise: across the first, middle, and final thirds of an episode, racing's output per call relative to control drops
from 0.47$\times$ and 0.56$\times$ down to 0.31$\times$ (0.50$\times$, 0.70$\times$, and 0.36$\times$ on the eight
both-succeeded pairs). Adopting the first valid tool call also filters out runaway turns: control incurred two
truncated 16,384-token replies on a failed \texttt{solve\_equation} cell and four text-only turns without a tool call
on \texttt{play\_tic\_tac\_toe}, whereas racing recorded zero degenerate turns across 408 calls. Conservatively holding
call counts and success rates at the offline replay baseline, combining $K = 3$ racing with our tool layer reduces
critical-path decode steps per success to 0.51 on LIBERO and 0.23 on RoboDojo
relative to the original agent (0.59$\times$ and 0.65$\times$ from racing alone
on top of our tool layer).

\paragraph{On a single edge chip, MoE expert divergence erases the gain.}
Despite the token-level win, three-way racing merely breaks even on a single chip (Figure~\ref{fig:racing}, right). To
beat a single stream on RoboDojo, each racing branch must retain at least 0.65 of single-stream
speed, meaning per-step latency can increase by at most 1.54$\times$. Under real model routing,
however, each of the three branches runs at 2,159\,tok/s versus 3,336\,tok/s for
one stream. This 1.55$\times$ per-step slowdown cancels the shorter reply length, leaving net
decode time virtually tied with a single reply.

The root cause is sparse MoE routing. Because decode is bound by reading expert weights, bandwidth demand scales with
the union of active experts across branches. Three racing branches activate 15.6 distinct experts
per layer per step, compared to 6 for one stream. Their expert overlap is only 0.20, nearly
identical to the 0.17 overlap between replies to unrelated calls, confirming that low
overlap is an intrinsic model property rather than an effect of shared context. Controlled overlap sweeps in the
simulator reinforce this limit. Forcing one shared expert per layer yields a union of 15.8
experts and 1,959\,tok/s per branch versus 3,108\,tok/s single-stream,
again breaking even. Even in the extreme case where all three branches select identical experts, each branch reaches
only 2,676\,tok/s, yielding roughly a 25\% speedup because shared dense layers and per-branch
KV reads still add step latency. Furthermore, because the break-even bar is proportional to single-stream speed, a
faster single-stream chip makes single-chip racing even harder to justify.

Two corollaries follow for single-chip deployments. First, this penalty is specific to sparse MoE routing and would
soften on a compact dense model: without divergent experts, all $K$ racing branches reuse 100\% of model weights on
every step, adding only per-branch KV and activation traffic and operating near the full-overlap regime above. Second,
for a sparse MoE model constrained to one chip, speculative decoding offers an alternative way to spend per-step
compute and bandwidth headroom along a single trajectory rather than splitting bandwidth across diverging branches.
Under a synthetic acceptance rate, our simulator reaches 4,313\,tok/s for a single stream,
1.28$\times$ faster than ordinary decode. Because this speedup depends strongly on the draft acceptance
rate, empirically comparing speculative decoding against racing on real embodied tool-calling traces remains an
important direction for future work.

\paragraph{Where MoE racing pays off: shared cloud pools and multi-chip edge deployments.}
For sparse MoE models, racing recovers its full token-level latency win whenever expert weight reads are no longer
multiplied on a single bottlenecked chip (Figure~\ref{fig:racing}, right). In a shared cloud pool serving 128
concurrent streams (modeled by multiplexing 128 streams on \chip{}), every decode step already loads nearly all experts
in the model: DRAM weight traffic per generated token drops from 13.7\,GB at one stream to
2.5\,GB, and each extra stream adds only 0.04$-$0.05\,ms to a
9.1\,ms step. Adding two racing branches for one robot slows other streams by roughly 1\% while
cutting that robot's decode latency to about 0.65 of its single-sample time, shifting the cost from
per-step latency to server capacity at 1.95$\times$ total decode work.

At the edge, the same speedup can be recovered by scaling out to multiple chips instead of multiplexing one: running
one branch per \chip{} chip eliminates expert-divergence contention at the cost of three weight and KV copies,
combining with our tool layer to reduce inference time per success to 18.9\,s on LIBERO
(0.66$\times$ of our single-chip agent, or 0.580 of original ORA on one chip) and
120.7\,s on RoboDojo (0.72$\times$ of our single-chip agent, or 0.249 of original ORA
on one chip). An alternative use of three chips is sharding a single
stream across them to triple aggregate 3D DRAM bandwidth. Whereas independent-chip racing requires no inter-chip
communication during decode and also filters out runaway turns, multi-chip sharding faces per-layer off-package
synchronization latency; determining which allocation wins depends on the board-level interconnect and remains open for
future work.

\section{Related Work}\label{sec:related}
\paragraph{Embodied LLM agents.}
End-to-end vision-language-action (VLA) models execute at control rate~\cite{brohan2023rt2,kim2024openvla,black2024pi0}, but perturbation and long-horizon benchmarks show that their accuracy drops under layout shifts~\cite{liberopro} and multi-stage memory tasks~\cite{robodojo}. Embodied LLM agents address this generalization gap by applying general reasoning to control, evolving from high-level skill planners~\cite{ahn2022saycan,huang2022inner} and code generators~\cite{liang2023cap,huang2023voxposer,huang2024rekep} into closed-loop agents that call perception and motion tools, inspect feedback, and replan~\cite{shi2026maestro,chen2026volo,ora2026code}. Recent work raises task success through stronger harnesses~\cite{capx2026,harnessvla,uniroboagent,openrua2026,roboprobe2026}, structured memory~\cite{zha2024droc,wang2025karma,lei2026robomemory,robotuse2026}, and self-improvement~\cite{wang2023voyager,tziafas2024lrll,xie2026uniskill,aspire2026,liu2026roboevo}. Across this literature, inference latency is repeatedly cited as a deployment barrier~\cite{shi2026maestro,lei2026robomemory,sridhar2026memer,galbot2026astra}, yet prior efficiency efforts mostly move search offline via skill compilation~\cite{elmaaroufi2026rho,bai2026compile} or report call and token counts without profiling wall-clock time~\cite{pyrualean2026}. Drawing on tool-augmented reasoning~\cite{gao2023pal,chen2023pot,schick2023toolformer}, we instead profile end-to-end runtime on an open-weight agent~\cite{ora2026code} and offload geometry, safety validation, and motion stabilization into tools to cut decode steps per successful task.

\paragraph{LLM inference profiling and serving.}
Modern LLM serving separates compute-bound prefill from memory-bound decode~\cite{patel2024splitwise,zhong2024distserve} and reuses prefix KV caches across multi-turn calls~\cite{kwon2023vllm,zheng2024sglang}, while roofline analyses~\cite{williams2009roofline,yuan2024llminference} show that batch-1 decode on edge GPUs remains memory-bound and underutilizes available bandwidth~\cite{chen2026physicalgap}. Recent studies profile inference in end-to-end VLA policies on edge accelerators~\cite{vishwanathan2026vla,zhou2026vlaxpu,jung2026beyondllm,xu2026vlahwbench}, measuring the stages of individual policy invocations. Our workload-level roofline characterizes full agent trajectories through the ratio of uncached input to output tokens $U/O$, showing how high prefix-cache hit rates keep closed-loop control decode-bound. At serving time, repeated sampling methods such as majority voting~\cite{wang2023selfconsistency} and verifier selection~\cite{brown2024monkeys} wait for all candidates to finish. Our racing analysis (Section~\ref{sec:res-racing}) adopts the first valid tool call like hedged requests~\cite{dean2013tail}, and characterizes how parallel sampling competes with speculative decoding~\cite{leviathan2023speculative,chen2023speculative} for single-chip bandwidth headroom.

\paragraph{Decode-oriented hardware for large MoE models.}
Because each decode step of a large mixture-of-experts model reads gigabytes of active weights for one token, specialized hardware places compute close to memory. Existing approaches span distributed on-chip SRAM~\cite{abts2022groq}, HBM processing-in-memory for attention and MoE layers~\cite{lee2021hbmpim,park2024attacc,yun2024duplex}, and monolithic 3D-stacked DRAM~\cite{pan2025stratum}, alongside low-precision weight formats such as NVFP4~\cite{nvfp4}. Most of these architectures optimize aggregate throughput across batched datacenter requests. A physical robot instead requires low single-stream latency over a long resident context, which our 3D-stacked architecture targets directly.

\section{Discussion and Limitations}\label{sec:discussion}
\paragraph{Generalizing the co-design method.}
Although our quantitative results reflect one open-weight MoE model at low reasoning effort across two manipulation
benchmarks, the underlying co-design methodology applies broadly as a workflow across other models, benchmarks, and
robot embodiments. Changing the backbone or task suite will shift the exact speedup numbers, but practitioners can
follow the same analytical loop: profile the phase split and ridge ratio $U/O$, size hardware for the resulting regime
($P/D > U/O$), and optimize the harness in the exact unit that the hardware leaves expensive. Switching to a dense model, a larger active parameter footprint, or a higher reasoning effort shifts the bytes read per token and the ratio $U/O$, yet preserves the separation between memory-bandwidth scaling and decode-step reduction. The tool layer generalizes along the same boundary: its three design principles transferred from single-arm manipulation on LIBERO-Pro to bimanual manipulation on RoboDojo, even though the concrete kinematics, refusal checks, and motion primitives were written for each embodiment.

\paragraph{Shifting bottlenecks after inference accelerates.}
Our hardware model covers model inference and does not include host-side tool execution or physical robot motion. When serving through a cloud API, inference latency dominates so completely that overlapping local work with model calls yields negligible gain. Once \chip{} reduces inference time per success to 28.6\,s on LIBERO-Pro and 167.9\,s on RoboDojo, host-side geometry computation, perception processing, and physical arm execution become comparable to inference time. Because a richer tool layer also adds host compute, especially on RoboDojo (Section~\ref{sec:res-tools}), the next system bottleneck shifts from synchronous inference speed to asynchronous pipelining. Future robot harnesses should overlap perception updates, grasp planning, and reachability verification with token generation, and begin planning the next stage while the manipulator executes the current motion primitive. Recent work on speculative tool execution and asynchronous agent I/O~\cite{ye2025speculative,sui2026paste,hooper2026speculative} shows how predicted read-only or isolated tool calls can run concurrently with LLM generation and commit upon verification; extending these techniques to embodied agents provides a natural path to hide host-side perception and geometry latency once inference is no longer the sole bottleneck, while keeping irreversible physical motions behind an explicit commit barrier.

\paragraph{Limitations.}
Several limitations bound the scope of our current results. On the hardware side, chip timings come from a pre-silicon
architectural performance model, while separate physical power and thermal modeling remains outside the scope of this
study; in addition, the NVFP4 weight format~\cite{nvfp4} has been validated on general language benchmarks rather than
closed-loop embodied control. Because \chip{} is evaluated pre-silicon, end-to-end co-design evaluation is conducted in
benchmark environments rather than on physical robot hardware. On the agent side, although the three tool-layer principles transfer across embodiments, their
concrete implementations rely on robot-specific kinematics and depth-based geometric checks that must be adapted for
new morphologies or noisy real-world sensing. In addition, the hardest RoboDojo tasks remain largely unsolved by both
agents, reflecting a broader boundary of high-level tool-calling policies: geometric tools prevent avoidable spatial
and reachability errors, but do not substitute for closed-loop force or tactile skills in contact-rich manipulation.
Finally, our end-to-end measurements evaluate one frozen, general-purpose open-weight MoE model (DeepSeek-V4.1-Flash)
at low reasoning effort. Although this backbone exhibits strong general visual and spatial reasoning, we do not know
whether or to what extent it was post-trained for embodied manipulation; our token reductions therefore reflect only
inference-time harness design rather than task-aligned model training. Other backbones or reasoning budgets may shift
the relative balance between hardware and tool-layer gains.

\section{Conclusion and Future Work}\label{sec:conclusion}
This report studied the latency bottleneck of closed-loop LLM robot policies and showed how hardware and agent
co-design address it. Profiling an open-weight agent across LIBERO-Pro and RoboDojo revealed that single-stream decode
accounts for roughly 80\% of total episode time. We formulated a workload-level roofline governed by the
uncached-input-to-output ratio $U/O$, demonstrating why high prefix-cache hit rates keep embodied control strictly
decode-bound. Guided by this analysis, we paired \chip{}, a memory-bandwidth-first chip using 3D-stacked DRAM, with a
geometry-aware tool layer built around three transferable principles: computing geometry directly, refusing invalid
actions before execution, and stabilizing low-level motion inside the executor. Together, \chip{}
(19.46$\times$ to 19.58$\times$) and the tool layer (1.14$\times$ on LIBERO-Pro
and 2.88$\times$ on RoboDojo) deliver multiplicative end-to-end speedups of 22.2$\times$ on
LIBERO-Pro and 56.4$\times$ on RoboDojo, cutting RoboDojo inference time per successful task from nearly
three hours to under 3 minutes. Finally, our racing analysis underscores a broader co-design
lesson: token-level savings translate into wall-clock speedups only when matched to the serving topology, paying off in
shared cloud pools or multi-chip deployments rather than on a single sparse-MoE edge chip.

\paragraph{Future work.}
Our findings point to four concrete directions for embodied co-design. First, asynchronous pipelining between inference and robot execution can hide remaining geometry-tool and arm-motion latency behind token generation. Second, training-side embodied adaptation can compress decode length beyond what a frozen-weight tool layer achieves: post-training or distilling multimodal LLMs specifically for manipulation, such as predicting compact tool calls or end-effector (EEF) target poses directly from visual observations, can eliminate much of the remaining intermediate text deliberation. Third, a single high-bandwidth chip can be studied for serving multiple robots with resident KV caches or running speculative decoding~\cite{leviathan2023speculative,chen2023speculative}, measuring real acceptance rates on structured tool-calling traces to compare its speedup against racing. Fourth, adding voltage--frequency power modeling will quantify the energy savings of clock scaling for mobile robots, since cutting the compute-clock frequency from 1.8\,GHz to 0.6\,GHz preserves 85\% of single-stream decode speed; extending the study to additional open-weight models and future hardware prototypes will test how far these gains carry in physical deployment.

\bibliographystyle{unsrt}
\bibliography{references}

\clearpage
\appendix
\setcounter{table}{0}
\setcounter{figure}{0}
\renewcommand{\thetable}{A\arabic{table}}
\renewcommand{\thefigure}{A\arabic{figure}}
\renewcommand{\theHtable}{A\arabic{table}}
\renewcommand{\theHfigure}{A\arabic{figure}}
\renewcommand{\topfraction}{0.92}
\renewcommand{\bottomfraction}{0.85}
\renewcommand{\textfraction}{0.05}
\renewcommand{\floatpagefraction}{0.78}
\section{Measurement Details}\label{app:measurement}

\paragraph{Trajectories.}
The LIBERO-Pro trajectories of Section~\ref{sec:workload} are the 800 episodes of one batch, one per cell
of eight suites (four base suites $\times$ two perturbations, \texttt{task} and \texttt{swap}, following
ORA~\cite{ora2026code}) $\times$ ten tasks $\times$ seeds 0--9. The RoboDojo trajectories cover 42 tasks $\times$
3 seeds $\times$ 2 layouts (248 matched episodes with valid logs on both agents out of 252, excluding four
cells missing valid environment logs; official leaderboard scores in Table~\ref{tab:robodojo-main} still count all 252
cells with missing cells scored as zero). A trajectory starts at the first observation, with the scene
loaded, and ends at the official verdict; scene start-up is excluded (median 18\,s on LIBERO-Pro,
61\,s on RoboDojo).

\paragraph{Model time.}
A call is priced at 2.0\,s $+$ uncached input $/$ 60k\,tok/s $+$ output $/$
170\,tok/s. The fixed overhead and decode speed are fitted to 878 calls to the official API
($R^2 = 0.99$). The prefill speed comes from a cache-busting test on the same API, which waits
0.6\,s plus 1.7\,s per 100k input tokens; the constant is already
part of the fixed overhead. In real calls the uncached input is too small to time directly, but the 878
calls bound its cost at 0.76\,s per 100k tokens, so the pricing can only overstate prefill.

\paragraph{Local time.}
Tools, physical execution, and request building are priced using unit costs calibrated on a dedicated RTX~5090
workstation (measuring mean per-call tool, actuation, and request latency on a subset of full trajectories).
Cross-validation against measured workstation trajectories confirms that the unit-cost model is unbiased, with median
per-trajectory local-time error of 11\% on LIBERO-Pro and 9\% on RoboDojo,
shifting overall decode share by at most 1.5 and 3.7 percentage points.

\paragraph{Phase breakdown.}
Table~\ref{tab:phases} lists the phase shares and mean durations plotted in Figure~\ref{fig:profile} for both
benchmarks, together with trajectory counts and median per-trajectory decode shares.

\begin{table}[tbp]
\centering\footnotesize
\setlength{\tabcolsep}{4pt}
\caption{Data behind Figure~\ref{fig:profile}: share of trajectory time per phase for original ORA, number of
trajectories $n$, mean trajectory duration, and median per-trajectory decode share.}
\label{tab:phases}
\fitwidth{%
\begin{tabular}{@{}llrrrrrrrr@{}}
\toprule
 & & \multicolumn{3}{c}{Model} & \multicolumn{3}{c}{Local} & & Median \\
\cmidrule(lr){3-5}\cmidrule(lr){6-8}
Trajectories & $n$ & Fixed & Prefill & Decode & Tools & Exec. & Request & Mean (min) & decode share \\
\midrule
LIBERO-Pro, all & 800 & 14\% & 1\%
  & \textbf{81\%} & 0.9\% & 1.9\%
  & 1.4\% & 9.2
  & 77\% \\
\quad successes & 664 & 15\% & 1\%
  & 78\% & 1.1\% & 2.1\%
  & 1.6\% & 5.9
  & 76\% \\
\quad failures & 136 & 11\% & 1\%
  & 84\% & 0.6\% & 1.8\%
  & 1.2\% & 25.3
  & 84\% \\
\midrule[0.25pt]
RoboDojo, all & 248 & 11\% & 1\%
  & \textbf{79\%} & 2.3\% & 3.3\%
  & 3.2\% & 18.2
  & 80\% \\
\quad successes & 26 & 13\% & 1\%
  & 75\% & 2.5\% & 4.3\%
  & 3.9\% & 10.0
  & 76\% \\
\quad failures & 222 & 11\% & 1\%
  & 80\% & 2.2\% & 3.3\%
  & 3.2\% & 19.1
  & 81\% \\
\bottomrule
\end{tabular}%
}
\end{table}

\begin{figure}[tbp]
\centering
\includegraphics[width=\linewidth]{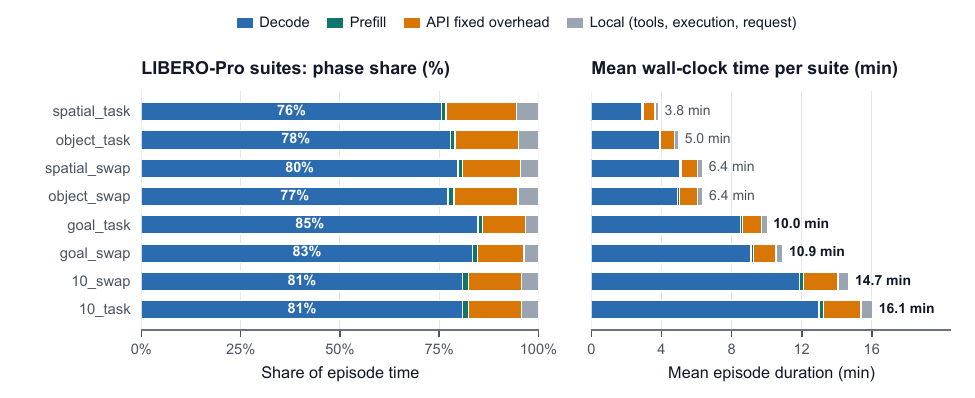}
\caption{Phase breakdown (left) and mean episode duration (right) across all eight LIBERO-Pro suites for original ORA
at official API speeds. Longer multi-stage suites (\texttt{goal} and \texttt{10}) carry both higher decode shares
(81\%--85\%) and 3--4$\times$ longer wall-clock durations than shorter spatial/object suites.}
\label{fig:profile-suites}
\end{figure}

\paragraph{Robustness to slower non-decode phases and per-suite consistency.}
To verify that decode dominance is not an artifact of fast workstation tools or optimistic prefill rates, we stress-test
the phase split under substantially slower local execution (3$-$6$\times$ slower) and up to
4$\times$ slower prefill (14.7k\,tok/s). Even under these conservative assumptions, decode still accounts
for 72\%--78\% of episode time on LIBERO-Pro and
77\%--77\% on RoboDojo:
\begin{center}\footnotesize
\begin{tabular}{@{}lrr@{}}
\toprule
Decode share of trajectory time & LIBERO-Pro & RoboDojo \\
\midrule
Main pricing & 81\% & 79\% \\
Local phases 3$-$6$\times$ slower & 72\% & 77\% \\
Prefill at 30k\,tok/s & 80\% & 79\% \\
Prefill at 14.7k\,tok/s (4$\times$ slower) & 78\% & 77\% \\
Per-trajectory median & 77\% & 80\% \\
\bottomrule
\end{tabular}
\end{center}
Figure~\ref{fig:profile-suites} further breaks down the eight LIBERO-Pro suites individually. Decode takes
76\%--85\% of episode time in every suite, with a clear horizon effect:
shorter single-stage suites (\texttt{spatial\_task} and \texttt{object\_task}, 3.8--5.0\,min per episode) sit at
76\%--78\% decode share, whereas longer multi-stage and goal-conditioned suites (\texttt{goal\_task},
\texttt{goal\_swap}, \texttt{10\_swap}, and \texttt{10\_task}, 10.0--16.1\,min per episode) push decode share to
81\%--85\% while multiplying wall-clock decode time by three to four times.

\section{\chip{} Specifications and Simulator Layers}\label{app:chip-spec}

Table~\ref{tab:chip-arch} summarizes the hardware design point of \chip{} described in Section~\ref{sec:chip},
Table~\ref{tab:sim} details the five architectural layers modeled by our discrete-event simulator, and
Table~\ref{tab:kernels} reports the complete kernel-level utilization and throughput metrics plotted in
Figure~\ref{fig:chip-kernels}.

\begin{table}[tbp]
\centering\footnotesize
\renewcommand{\arraystretch}{1.14}
\setlength{\tabcolsep}{6pt}
\caption{Design point of \chip{} evaluated in this work. On-chip SRAM service capacity and sustained 3D DRAM bandwidth
are candidate design assumptions.}
\label{tab:chip-arch}
\begin{tabularx}{\linewidth}{@{}>{\bfseries\raggedright\arraybackslash}p{4.0cm}>{\raggedright\arraybackslash}X@{}}
\toprule
Parameter & \textbf{Design point} \\
\midrule
Package & 2 logic dies, roughly 800\,mm$^2$ each; 64 PEs, 1 application processor, and 8-layer 3D DRAM per die \\
\midrule[0.25pt]
PE compute units & 1 Tensor core, 1 256-lane Vector core, 1 RISC-V Scalar core \\
\midrule[0.25pt]
Tensor $M \times K \times N$ per PE/cycle & BF16 $4 \times 32 \times 16$, FP8 $8 \times 32 \times 32$, FP4 $8 \times 64 \times 32$; exclusive array, 2\,FLOP/MAC \\
\midrule[0.25pt]
Whole-chip raw peak & At 1.8\,GHz default: BF16 0.944, FP8 3.775, FP4 7.55\,PFLOP/s; at 1.2\,GHz: 0.629, 2.517, and 5.033\,PFLOP/s \\
\midrule[0.25pt]
On-chip SRAM & Unified on-chip SRAM per PE, accessible by both Tensor and Vector units \\
\midrule[0.25pt]
3D DRAM \& DMA & 512\,GB total at 4\,GB/PE, $128 \times 4 \times 8$ banks; 64\,TB/s nominal, 57.6\,TB/s sustained at 90\% efficiency; 2,048-bit DMA at 1.953125\,GHz, 500\,GB/s theoretical per PE \\
\midrule[0.25pt]
Off-chip DDR & 256\,GB external DDR hosting the 203\,GB Engram tables \\
\midrule[0.25pt]
Interconnect & NoC injection 256\,GB/s per PE; shared package D2D service cap 2\,TB/s \\
\bottomrule
\end{tabularx}
\end{table}

\begin{table}[tbp]
\centering\footnotesize
\renewcommand{\arraystretch}{1.14}
\setlength{\tabcolsep}{6pt}
\caption{Hardware behavior modeled across the five architectural layers in our discrete-event simulator.}
\label{tab:sim}
\begin{tabularx}{\linewidth}{@{}>{\bfseries\raggedright\arraybackslash}p{4.0cm}>{\raggedright\arraybackslash}X@{}}
\toprule
Modeling layer & \textbf{Modeled hardware behavior} \\
\midrule
Tensor instructions & Timed by native per-core per-cycle $M \times K \times N$ shapes, capturing matrix tiling, effective MACs, tail-tile padding, accumulation, and fine-grained issue and operand-supply timing for key kernels. \\
\midrule[0.25pt]
Vector, Scalar, and dispatch & Vector timed by general-purpose lane and dedicated-operator throughput; Scalar handles address calculation, DMA descriptor setup, and dispatch. Base dispatch overhead is 10.5\,ns at 1.2\,GHz across the 0.6, 1.2, and 1.8\,GHz compute tiers. \\
\midrule[0.25pt]
On-chip SRAM and DMA & Models SRAM capacity, effective bandwidth, access contention, and data residency. DMA transfers overlap with ready compute, bounded by frequency, port width, and finite command and burst credits. \\
\midrule[0.25pt]
3D DRAM, controller, and DDR & 4\,KiB cross-channel interleaving and 128\,B bursts mapped to banks. General transfers are timed by the busiest bank; streaming expert fetches advance per-bank queues and return buffers burst by burst. Startup latency is 32\,ns for stacked DRAM and 75\,ns for external Engram DDR. \\
\midrule[0.25pt]
NoC and D2D & Accounts separately for local, intra-die cross-PE, and cross-die traffic. NoC models injection ports, aggregate link bandwidth, hop count, and request credits; D2D enforces a 2\,TB/s shared transfer budget. \\
\bottomrule
\end{tabularx}
\end{table}

\begin{table}[tbp]
\centering\footnotesize
\setlength{\tabcolsep}{5pt}
\caption{Kernel-level compute utilization (MFU) and effective weight-bandwidth utilization on \chip{} for a cold 4K
text request under the same frozen weight layout (plotted in Figure~\ref{fig:chip-kernels}). Single-stream decode uses
speculative decoding with up to 3 draft tokens per step; three-stream decode uses standard autoregressive decoding.
Effective weight bandwidth is normalized to the 57.6\,TB/s sustained 3D DRAM cap.}
\label{tab:kernels}
\fitwidth{%
\begin{tabular}{@{}lrr@{}}
\toprule
Metric (cold 4K text, same deployment) & 1.2\,GHz & 1.8\,GHz \\
\midrule
Prefill whole-chip Tensor MFU & 67.8\% & 59.6\% \\
Prefill language sparse attention (BF16) & 95.75\% & 94.26\% \\
Prefill front 20-layer expert projections (FP4) & 62.52\% & 55.21\% \\
Prefill rear 20-layer expert projections (eff. weight BW) & 80.89\% & 81.20\% \\
\midrule[0.25pt]
Decode whole-chip Tensor MFU (1-stream / 3-stream) & 13.6\% / 11.8\% & 9.2\% / 8.0\% \\
Decode sparse attention, BF16 (1-stream / 3-stream) & 50.93\% / 47.26\% & 35.05\% / 32.59\% \\
Decode routed-expert projections, eff. weight BW (1- / 3-stream) & 96.39\% / 95.55\% & 96.80\% / 96.02\% \\
Decode full MoE incl.\ dispatch, shared \& combine, eff. BW (1- / 3-stream) & 91.68\% / 90.46\% & 92.48\% / 91.02\% \\
\midrule[0.25pt]
Prefill throughput (input positions/s) & 77,200 & 101,805 \\
Decode throughput, 1-stream / 3-stream per-branch / 3-stream total (tok/s) & 4,216 / 2,002 / 6,005 & 4,307 / 2,039 / 6,117 \\
\bottomrule
\end{tabular}%
}
\end{table}

\section{End-to-End Speedup, Clock Scaling, and Layouts}\label{app:chip}

\paragraph{Stage-by-stage end-to-end speedup.}
Table~\ref{tab:main} archives the exact numbers plotted in Figure~\ref{fig:waterfall}. Comparing per-episode and
per-success times highlights the two distinct ways the tool layer compounds with \chip{}. On LIBERO-Pro, per-episode
chip time drops from 27.1\,s to 24.4\,s while successes rise slightly, yielding a
1.14$\times$ harness factor on top of \chip{}'s 19.46$\times$ speedup. On RoboDojo,
per-episode chip time stays nearly flat (50.7\,s to 49.4\,s), yet eliminating
avoidable failures nearly triples successes (26 to 73), multiplying \chip{}'s
19.58$\times$ speedup by 2.88$\times$ to reach 56.4$\times$ overall.

\begin{table}[tbp]
\centering\footnotesize
\setlength{\tabcolsep}{6pt}
\caption{End-to-end inference speedup from original ORA on the official API to our agent on \chip{} (1.8\,GHz, single
stream). Inference time only. Step factors are relative to the row above; total factors are relative to the official
API.}
\label{tab:main}
\begin{tabular}{@{}lrrrr@{}}
\toprule
Configuration & Successes & Time / ep. (s) & Time / succ. (s) & Speedup (Step / Total) \\
\midrule
\multicolumn{5}{@{}l}{\emph{LIBERO-Pro (800 pairs)}} \\
Original ORA + Official API & 664\,/\,800
  & 526.3 & 634.1 & 1.0$\times$ \\
Original ORA + \chip{} & 664\,/\,800
  & 27.1 & 32.6 & 19.46$\times$ / 19.46$\times$ \\
\textbf{Ours + \chip{}} & \textbf{682\,/\,800}
  & \textbf{24.4} & \textbf{28.6}
  & 1.14$\times$ / \textbf{22.2$\times$} \\
\midrule
\multicolumn{5}{@{}l}{\emph{RoboDojo (248 cells)}} \\
Original ORA + Official API & 26\,/\,248
  & 993.5 & 9,476.6 & 1.0$\times$ \\
Original ORA + \chip{} & 26\,/\,248
  & 50.7 & 484.0 & 19.58$\times$ / 19.58$\times$ \\
\textbf{Ours + \chip{}} & \textbf{73\,/\,248}
  & \textbf{49.4} & \textbf{167.9}
  & 2.88$\times$ / \textbf{56.4$\times$} \\
\bottomrule
\end{tabular}
\end{table}

\paragraph{Clock scaling invariance.}
Table~\ref{tab:clocks} repeats the full trajectory replay across all three compute-clock settings. Two operational
takeaways stand out. First, 1.2\,GHz is a practical energy-saving point: cutting the compute-clock frequency by one
third retains 97\% of decode speed and adds only +8\%--+7\% to
per-success inference time, while keeping vision encoding below 2.1\%. Second, the relative speedup of our tool layer
(\texttt{Ours / original}) stays invariant across settings at 0.876--0.883 on
LIBERO-Pro and 0.347 on RoboDojo, confirming that harness-side decode reduction compounds cleanly
regardless of the chip's power--frequency operating point.

\begin{table}[tbp]
\centering\footnotesize
\setlength{\tabcolsep}{4pt}
\caption{Inference time per success on \chip{} across three compute-clock settings. Effective speeds are decode steps
over decode time and uncached input over prefill time on our agent's calls. Vision: share of the vision encoder in
chip time when included (our agent), excluded from the other columns.}
\label{tab:clocks}
\fitwidth{%
\begin{tabular}{@{}llrrrrrrrr@{}}
\toprule
Freq. & Benchmark & Original & Ours & Ours / & \multicolumn{2}{c}{Decode share} & Decode & Prefill & Vision \\
\cmidrule(lr){6-7}
 & & (s) & (s) & original & original & ours & (tok/s) & (tok/s) & share \\
\midrule
1.8\,GHz & LIBERO-Pro & 32.6 & 28.6 & 0.876 & 83.8\%
  & 83.0\% & 3,333 & 102,492 & 1.3\% \\
 & RoboDojo & 484.0 & 167.9 & 0.347 & 86.9\%
  & 86.8\% & 3,330 & 100,165 & 1.6\% \\
\midrule[0.25pt]
1.2\,GHz & LIBERO-Pro & 35.3 & 31.0 & 0.879 & 79.8\%
  & 78.8\% & 3,230 & 75,902 & 1.8\% \\
 & RoboDojo & 519.5 & 180.2 & 0.347 & 83.6\%
  & 83.5\% & 3,226 & 74,505 & 2.1\% \\
\midrule[0.25pt]
0.6\,GHz & LIBERO-Pro & 44.9 & 39.6 & 0.883 & 71.5\%
  & 70.3\% & 2,836 & 42,352 & 2.7\% \\
 & RoboDojo & 647.2 & 224.6 & 0.347 & 76.4\%
  & 76.3\% & 2,831 & 41,682 & 3.2\% \\
\bottomrule
\end{tabular}%
}
\end{table}

\paragraph{Weight-layout trade-off.}
Table~\ref{tab:layouts} compares three reference expert-sharding layouts prior to the final decode kernel
optimizations. Because single-stream decode cannot
amortize weight reads across a large batch, sharding each active expert across all 128 PEs
(\emph{Decode-first}) maximizes aggregate 3D DRAM bank parallelism and outperforms the \emph{Balanced} (32-PE) layout
by 1.09$\times$ and the \emph{Prefill-first} (8-PE) layout by
1.39--1.41$\times$, while changing prefill throughput by only
5\%. Again, the agent ratio (\texttt{Ours / original}) remains unchanged across layouts.

\begin{table}[tbp]
\centering\footnotesize
\setlength{\tabcolsep}{4.5pt}
\caption{Inference time per success (s) on the three reference layouts, which shard each expert over a different
number of PEs on the same hardware. Last column: original agent's time relative to the decode-first layout
(LIBERO-Pro / RoboDojo).}
\label{tab:layouts}
\fitwidth{%
\begin{tabular}{@{}lrrrrrrrr@{}}
\toprule
Layout & PEs & 4K decode & \multicolumn{2}{c}{LIBERO-Pro} & \multicolumn{2}{c}{RoboDojo} & Ours / & Original vs. \\
\cmidrule(lr){4-5}\cmidrule(lr){6-7}
 & per expert & (tok/s) & original & ours & original & ours & original & decode-first \\
\midrule
Decode-first & 128 & 3,044 & 37.0 & 32.4
  & 544.4 & 188.8 & 0.876\,/\,0.347
  & 1.00\,/\,1.00 \\
\midrule[0.25pt]
Balanced & 32 & 2,739 & 40.2 & 35.2
  & 593.8 & 205.9 & 0.875\,/\,0.347
  & 1.09\,/\,1.09 \\
\midrule[0.25pt]
Prefill-first & 8 & 2,036 & 51.6 & 45.0
  & 768.6 & 266.4 & 0.872\,/\,0.347
  & 1.39\,/\,1.41 \\
\bottomrule
\end{tabular}%
}
\end{table}

\section{Tool Layer Specifications}\label{app:tools}

Our tool layer extends the default tool surface of \textbf{ORA}~\cite{ora2026code} (evaluated with the same open-weight
DeepSeek-V4.1-Flash policy and public-observation contract). Table~\ref{tab:tool-diff} summarizes what original ORA
provides versus what our layer modifies or adds across both embodiments. All modules rely solely on public RGB-D
observations, camera calibrations, robot proprioception, and the robot's published kinematic model; no privileged
ground-truth scene state is accessed. Each addition targets a specific geometric or physical failure mode observed in
original ORA trajectories.

\begin{table}[tbp]
\centering\footnotesize
\renewcommand{\arraystretch}{1.14}
\setlength{\tabcolsep}{5pt}
\caption{Comparison between the original ORA tool surface and our tool-layer extensions. All additions use only public
RGB-D observations, robot proprioception, and published kinematics. On LIBERO-Pro, only 3 of
18 existing tools are modified and the system prompt stays byte-identical.}
\label{tab:tool-diff}
\begin{tabularx}{\linewidth}{@{}>{\raggedright\arraybackslash}p{2.9cm}>{\raggedright\arraybackslash}p{2.7cm}>{\raggedright\arraybackslash}X>{\raggedright\arraybackslash}p{1.9cm}@{}}
\toprule
\textbf{Tool / Component} & \textbf{Original ORA} & \textbf{Our Tool Layer Addition} & \textbf{Active On} \\
\midrule
\texttt{vision\_ground} \emph{(modified)} & RGB-D object grounding \& 3D localization & Planar face fitting \& protrusion segmentation (surface normal, pull axis, annotated overlay) & LIBERO-Pro \\
\midrule[0.25pt]
\texttt{grasp\_plan} \emph{(modified)} & Learned grasp proposer & Analytical geometric grasps (part-normal approach, rim pinch, side clearance, top-band centering) \& reachability ranking & Both \\
\midrule[0.25pt]
\texttt{move\_pose} \& pose primitives \emph{(modified)} & Executes target pose directly & Pre-execution observed-depth collision check \& IK refusal returning minimum lift/offset or farthest reachable pose; symmetric wrist-roll & Both \emph{(IK/roll: RoboDojo)} \\
\midrule[0.25pt]
\texttt{reach\_options} \emph{(new)} & Not available & Read-only IK query reporting per-arm reachability (vertical/tilted) and shared bimanual handover zone & RoboDojo \\
\midrule[0.25pt]
\texttt{slide\_place} \emph{(new)} & Not available (open-loop moves) & Closed-loop tabletop alignment registering observed top face to target outline using post-grasp pose & RoboDojo \\
\midrule[0.25pt]
Low-level executor \emph{(modified)} & Direct joint interpolation & Zero-token stability rules: sub-stepped held carry, axial retreat after release, depth-aware obstacle lift & RoboDojo \\
\bottomrule
\end{tabularx}
\end{table}

\paragraph{Single-arm LIBERO-Pro extensions (relative to ORA).}
Because the LIBERO-Pro backend already includes a motion planner, extending ORA requires modifying only
3 of its 18 tools while leaving the system prompt byte-identical:
\begin{itemize}
  \item \textbf{Observed collision world with actionable refusal.} Merging multi-view depth points into a voxelized
  collision representation lets \texttt{move\_pose} detect impending hand, arm, or held-object penetration before
  actuation. Rather than returning a bare error that forces trial-and-error replanning, each refusal reports the
  offending link and the minimum collision-free lift or lateral offset so the model can correct its command in one turn.
  \item \textbf{Surface and protrusion geometry.} Pure RGB views obscure handle orientation and pull direction on
  drawers and doors. On \texttt{vision\_ground}, fitting dominant planar faces from depth and segmenting protruding
  parts directly exposes surface normals, principal axes, and an annotated overlay; when the learned grasp proposer
  leaves slots unfilled, \texttt{grasp\_plan} appends a geometric candidate approaching along the surface normal and
  closing across the narrow axis.
\end{itemize}

\paragraph{Dual-arm RoboDojo extensions (relative to ORA).}
Unlike LIBERO-Pro, the dual-arm RoboDojo controller performs direct joint interpolation without built-in scene
collision checking. Relative to original ORA, the layer adds five complementary capabilities grounded in depth and
kinematics:
\begin{itemize}
  \item \textbf{Geometry-constrained grasp families.} Learned grasp proposers often miss thin-walled containers and
  tall upright objects. Alongside the learned proposer, \texttt{grasp\_plan} synthesizes analytical candidates from
  public depth, including rim pinches aligned with outer-wall flare, side grasps checked for lateral clearance, and
  top-band centered grasps, reducing the model's need to guess grasp coordinates in text.
  \item \textbf{Closed-loop planar placement (\texttt{slide\_place}).} Open-loop pushing frequently slips or misaligns
  tabletop objects. \texttt{slide\_place} registers the object's observed top face to the target outline, chooses a
  grasp whose fingers clear surrounding obstacles, and translates the held object closely along the table surface using
  its measured post-grasp pose.
  \item \textbf{Dual-arm reachability (\texttt{reach\_options}).} Without explicit workspace feedback, a bimanual agent
  wastes turns attempting grasps with the wrong arm. Querying read-only inverse kinematics directly reports which arm
  can reach a target vertically or tilted, and identifies the shared handover zone where both arms overlap.
  \item \textbf{Pre-execution IK and collision refusal.} Before submitting any pose command, \texttt{move\_pose} and
  related primitives verify kinematic feasibility and check targets against observed depth columns. Unreachable targets
  are refused before moving the robot while returning the farthest reachable pose and nearest valid orientation;
  empty-jaw moves automatically pick the symmetric wrist-roll orientation with larger joint-limit margin, and grasp
  pools are pre-ranked by reachability before display.
  \item \textbf{Zero-token executor stability rules.} Low-level contact stability does not require language reasoning.
  Inside the executor, held translations are automatically segmented into short sub-steps to prevent slip, releasing an
  object triggers an axial retreat before lateral motion, and held transport paths lift smoothly over obstacles
  detected in depth.
\end{itemize}

\section{LIBERO-Pro per Suite}\label{app:libero}

Table~\ref{tab:libero-suites} breaks down per-episode and per-success decode tokens across all eight LIBERO-Pro suites.
Our tool layer lowers decode tokens per success on 7 of 8 suites, with the largest reductions on
\texttt{spatial\_swap} ($-$42\%) and the long-horizon \texttt{10\_task} suite
($-$28\%). Two boundary suites illustrate how per-episode and per-success metrics interact. On
\texttt{10\_task}, tokens per episode on matched successes rise slightly (+18\%) as the agent
verifies multi-stage placements more carefully, yet lifting successes from 54 to
68 cuts overall decode tokens per success by $-$28\%. Conversely, on
\texttt{spatial\_task}, original ORA already achieves 100/100 success; three near-surface collision refusals
(97/100) slightly raise per-success tokens (+16\%) even
though matched-success episodes are shorter ($-$7\%).

\begin{table}[tbp]
\centering\footnotesize
\setlength{\tabcolsep}{4pt}
\caption{LIBERO-Pro per suite. Output tokens per episode on the pairs where both sides succeed, and per success over
all pairs.}
\label{tab:libero-suites}
\fitwidth{%
\begin{tabular}{@{}lrrrrrrr@{}}
\toprule
 & & \multicolumn{2}{c}{Successes} & \multicolumn{2}{c}{Both succeeded} & \multicolumn{2}{c}{Per success} \\
\cmidrule(lr){3-4}\cmidrule(lr){5-6}\cmidrule(lr){7-8}
Suite & Pairs & Orig. & Ours & Pairs & Output/episode & Orig.\,$\to$\,ours & Change \\
\midrule
\texttt{goal\_swap} & 100 & 80 & 83 & 75 & $-$23\% & 116.3k\,$\to$\,95.9k & $-$18\% \\
\texttt{goal\_task} & 100 & 83 & 80 & 74 & $-$23\% & 104.6k\,$\to$\,101.9k & $-$3\% \\
\midrule[0.25pt]
\texttt{10\_swap} & 100 & 63 & 70 & 52 & $-$8\% & 192.4k\,$\to$\,157.9k & $-$18\% \\
\texttt{10\_task} & 100 & 54 & 68 & 44 & +18\% & 245.4k\,$\to$\,177.1k & $-$28\% \\
\midrule[0.25pt]
\texttt{object\_swap} & 100 & 96 & 92 & 89 & $-$8\% & 52.3k\,$\to$\,49.9k & $-$5\% \\
\texttt{object\_task} & 100 & 96 & 96 & 93 & $-$12\% & 41.2k\,$\to$\,37.9k & $-$8\% \\
\midrule[0.25pt]
\texttt{spatial\_swap} & 100 & 92 & 96 & 92 & $-$37\% & 56.1k\,$\to$\,32.6k & $-$42\% \\
\texttt{spatial\_task} & 100 & 100 & 97 & 97 & $-$7\% & 29.6k\,$\to$\,34.2k & +16\% \\
\midrule
All & 800 & 664 & 682 & 616 & $-$14\% & 91.0k\,$\to$\,79.0k & $-$13\% \\
\bottomrule
\end{tabular}%
}
\end{table}

\section{Racing Details}\label{app:racing}

Table~\ref{tab:racing-k} reports the offline critical-path versus total-decode sweep across branch counts $K$,
explaining why Section~\ref{sec:res-racing} focuses on $K = 3$. Moving from $K = 1$ to $K = 3$ captures the bulk of the
latency gain, shortening adopted replies to 0.65 on RoboDojo and 0.59 on LIBERO-Pro at
1.95--1.78$\times$ total decode work. Beyond $K = 3$, returns diminish rapidly: pushing to
$K = 8$ on RoboDojo trims only another 16 percentage points off the critical path (0.49) while doubling
total decode cost to 3.95$\times$.

Table~\ref{tab:racing-quality} evaluates whether $K = 3$ racing stays consistent with standard single-sample decoding
on the same recorded calls. For each call, we draw multiple independent replies and measure how often the adopted reply
(either a random single sample or the shortest of $K = 3$ samples) agrees with the majority choice of the remaining
samples, both on tool name alone and jointly on tool name and arguments. On RoboDojo, we also replay action-taking
replies for one step in the environment across 36 branch points
(23 episodes) and record the single-step bad-outcome rate, defined as failing to complete the
commanded motion or dropping a held object. Across all four metrics, selecting the shortest valid reply closely tracks
a random single sample.

\begin{table}[!ht]
\centering\footnotesize
\caption{Racing offline: adopted-reply length (critical path) and total decode (cost) relative to one sample.}
\label{tab:racing-k}
\begin{tabular}{@{}lrrrrr@{}}
\toprule
$K$ & 2 & 3 & 4 & 5 & 8 \\
\midrule
RoboDojo, adopted length & 0.75 & 0.65 & 0.59 & 0.56 & 0.49 \\
RoboDojo, total decode & 1.49 & 1.95 & 2.38 & 2.79 & 3.95 \\
\midrule[0.25pt]
LIBERO-Pro, adopted length & 0.69 & 0.59 & 0.54 & 0.50 & -- \\
LIBERO-Pro, total decode & 1.39 & 1.78 & 2.14 & 2.49 & -- \\
\bottomrule
\end{tabular}

\vspace{14pt}
\caption{Offline decision-consistency comparison between a random single sample and $K = 3$ racing on the same call.}
\label{tab:racing-quality}
\begin{tabular}{@{}lrr@{}}
\toprule
Metric & Random sample & Racing ($K = 3$) \\
\midrule
RoboDojo tool-choice agreement & 70.5\% & 72.1\% \\
\midrule[0.25pt]
RoboDojo tool + argument agreement & 53.7\% & 56.0\% \\
\midrule[0.25pt]
LIBERO-Pro tool-choice agreement & 58.7\% & 59.3\% \\
\midrule[0.25pt]
RoboDojo single-step bad-outcome rate & 26.8\% & 23.4\% \\
\bottomrule
\end{tabular}
\end{table}

\end{document}